\documentclass[10pt,twocolumn,letterpaper]{article}

\usepackage[pagenumbers]{cvpr}

\usepackage{multirow}
\usepackage{caption,subcaption,booktabs}
\usepackage{colortbl}
\usepackage{longtable}

\newcommand{\ra}[1]{\renewcommand{\arraystretch}{#1}}
\usepackage{pifont}%
\usepackage{makecell}

\usepackage{bm}
\usepackage{mathtools}

\makeatletter
\newcommand{\defbold}[1]{%
  \@ifundefined{v#1}%
    {\expandafter\newcommand\csname v#1\endcsname{{\bm{#1}}}}%
    {\PackageWarningNoLine{preamble}{\@backslashchar v#1 already defined, skipped}}}
\@for\@tmp:=a,b,c,d,e,f,g,h,i,j,k,l,m,n,o,p,q,r,s,t,u,v,w,x,y,z,%
            A,B,C,D,E,F,G,H,I,J,K,L,M,N,O,P,Q,R,S,T,U,V,W,X,Y,Z\do{%
  \expandafter\defbold\expandafter{\@tmp}}
\makeatother

\newcommand{\vbeta}{{\bm{\beta}}}

\newcommand{\vepsilon}{{\bm{\epsilon}}}

\newcommand{\vtau}{{\bm{\tau}}}

\newcommand{\R}{\mathbb{R}}

\newcommand{\x}{\ensuremath{\times}}

\newcommand{\stackhead}[3]{\multirow{-3}{*}{\begin{tabular}{@{}c@{}}#1\\#2\\#3\end{tabular}}}

\definecolor{cvprblue}{rgb}{0.21,0.49,0.74}
\usepackage[pagebackref,breaklinks,colorlinks,allcolors=cvprblue]{hyperref}

\title{Comet: Growing Full-Body Motion from Egocentric Observations}

\author{
Chaitanya Patel$^{1,2}$ \quad
Mathis Petrovich$^{1}$ \quad
Davis Rempe$^{1}$ \quad
Yufei Ye$^{1}$ \quad
Kevin Xie$^{1}$ \\
Ehsan Adeli$^{2}$ \quad
Umar Iqbal$^{1}$ \quad
Jiefeng Li$^{1}$ \\[4pt]
$^{1}$NVIDIA \qquad $^{2}$Stanford University}

\begin{document}

\twocolumn[{%
\renewcommand\twocolumn[1][]{#1}%
\maketitle
\begin{center}
    \centering
    \vspace{-20.17pt}
    {\small \url{https://research.nvidia.com/labs/dair/comet/}}\par
    \vspace{15.565pt}
    \captionsetup{type=figure}
    \includegraphics[width=\textwidth]{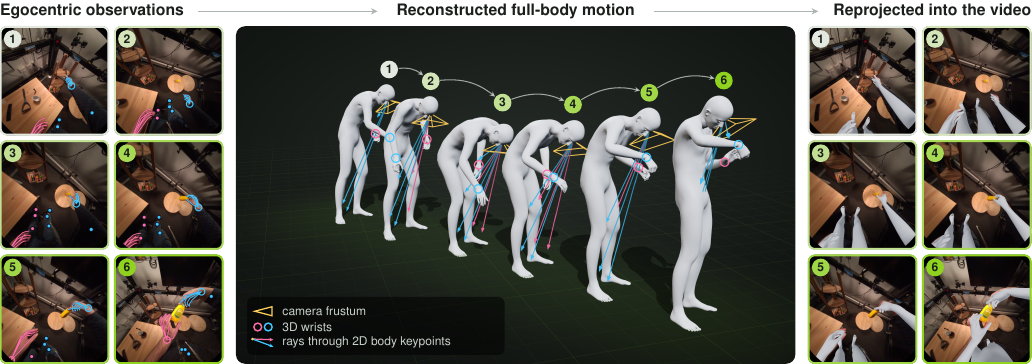}
    \captionof{figure}{
\textbf{Comet} is a motion diffusion model that reconstructs the full-body motion of the wearer from egocentric observations. Beyond the camera trajectory and 3D hand poses, it exploits the body joints that are only partially and intermittently visible. Since accurately estimating the 3D positions of all body joints is challenging, Comet adopts a ray-depth representation in which a detected 2D keypoint constrains the viewing direction of its joint through imputation. The unobserved depth is completed by the learned motion prior.
To handle noisy and unreliable detections, Comet assigns an independent diffusion noise level to each observation component.
}
    \label{fig:teaser}
\end{center}%
}]

\makeatletter
\makeatother

\maketitle
\begin{abstract}
Recovering full-body motion from head-mounted sensors is severely underconstrained: the camera trajectory is available, but the wearer's hands and body are observed only intermittently. Image-based detections introduce additional uncertainty, as errors like jitter can propagate into the reconstructed motion. We present Comet\footnote{A comet is a Linckia sea star regrowing its body from one arm.}, a motion diffusion model that formulates egocentric full-body reconstruction as generative motion inpainting. Our camera-rooted motion representation includes joint ray--depth features, allowing heterogeneous observations to directly overwrite subsets of the motion features during generation. The camera trajectory specifies root motion, 3D wrist observations provide both ray and depth, and 2D body keypoints constrain joint rays while leaving depth unknown. Comet learns to complete the remaining motion through masked conditioning, accommodating varying combinations of sparse and intermittent observations. To handle unreliable detections, we introduce noise-aware conditioning that pairs each observation with a diffusion noise level reflecting its expected error. This allows Comet to follow clean observations closely while refining noisy ones through the learned motion prior. Comet outperforms prior methods in motion accuracy and quality, both on motion-capture benchmarks with simulated clean observations and on real-world benchmarks with noisy detections. We demonstrate its use in augmenting egocentric videos with full-body motion annotations for both human and humanoid robot skeletons.
\end{abstract}

\section{Introduction}
\label{sec:intro}

Estimating a person's full-body motion from a worn head-mounted device, such as an AR/VR headset or smart glasses, enables various applications in avatar animation, motion-based gaming, health monitoring, and assistive technologies. It also offers a scalable way to collect human motion data for humanoid robots. These devices already provide useful signals for reconstruction: on-device SLAM estimates the metric trajectory of the camera, and hand trackers recover hand motion when the hands are in view. However, most of the body is rarely observed. The hands are visible mainly during manipulation, while the torso and legs appear only occasionally. Reconstructing full-body motion is therefore heavily underconstrained by egocentric observations, requiring a learned motion prior to resolve the ambiguity~\cite{egoallo,omniegocap,egoforce}.

The central challenge is to balance observation fidelity with motion plausibility. When a body part is reliably observed, its reconstruction should agree with the available evidence. When it is unobserved, the model must infer plausible motion consistent with the rest of the body. Image-based observations introduce an additional challenge: detections may contain jitter, drift, or failures, and conditioning on these imperfect estimates can degrade the reconstruction. An effective method must therefore accommodate observations that vary in both availability and reliability.

Existing approaches address only parts of this problem. Sparse-tracking methods~\cite{avatarposer,avatarsgrowlegs,bodiffusion,egoposer} reconstruct full-body motion from headset and hand-controller poses, while egocentric methods~\cite{egoallo,omniegocap,egoforce} combine the headset trajectory with hand poses estimated from egocentric video. These approaches rely on a learned prior to infer the remaining body motion, leaving other visible body parts without explicit constraints. Methods that incorporate holistic image features~\cite{hmd2,uniegomotion,egolm,ego4o} capture additional visual context, but require large-scale paired video--motion data and do not explicitly enforce agreement with visible body locations. Approaches using dedicated downward-facing cameras~\cite{mo2cap2,xregopose,unrealego,sceneego,egowholebody,simpleego,evapose} estimate pose directly from images, but their dependence on a particular imaging setup limits transfer across camera rigs, viewpoints, and lens distortions~\cite{evapose}. Furthermore, errors in estimated observations can propagate into the generated motion, affecting both the observed joints and the inferred body motion.

To address these limitations, we present Comet, a motion diffusion model that formulates egocentric full-body reconstruction as generative inpainting. 
Our key idea is a motion representation that enables both 2D and 3D egocentric observations to cleanly condition generation through imputation.
In this representation, the skeleton root is placed at the egocentric camera and joints are represented as ray-depth features: a unit ray from the camera center to each joint and a metric depth along that ray. This provides a common geometric interface for heterogeneous observations. The headset trajectory specifies root motion, a 3D hand observation specifies both ray and depth, and a 2D body keypoint detection specifies a ray while leaving depth unobserved. Thus, partial observations become known components of the motion representation, and reconstruction becomes the task of completing its missing components.

This formulation separates motion generation from image appearance and camera-specific projection. Comet receives geometric observations rather than image features, allowing detections from different calibrated cameras to be expressed in the same representation. It incorporates observations from 2D detectors and 3D hand trackers without requiring a separately learned 2D-to-3D lifting model. Rather than predicting only local motion relative to the headset trajectory~\cite{egoallo,omniegocap} or supplying observations as auxiliary conditioning inputs~\cite{uniegomotion,egoego}, Comet directly incorporates the observed quantities into the motion being reconstructed.

To learn this completion task, we follow~\cite{kimodo} and adopt a masked conditioning scheme that writes observed components into the noisy motion at every denoising step. Trained with randomly sampled observation masks, Comet handles any combination of 2D and 3D observations. To accommodate unreliable detections, we extend this scheme with noise-aware conditioning, which assigns each observed component an independent diffusion noise level. Clean observations receive level zero and are enforced, while each detection receives a level reflecting its expected error and is refined through the learned motion prior.

We evaluate Comet on both clean observations simulated from motion capture, along with real-world benchmarks with detected observations. Trained on the same data as prior egocentric methods, Comet follows clean observations exactly, reduces MPJPE by $18$\% on Bones Seed~\cite{bonesseed} and $45$\% on AMASS~\cite{amass}, and roughly halves foot skate. Compared to prior work on real-world video (Ego-Exo4D~\cite{egoexo4d} and OmniEgoDB~\cite{omniegocap}), Comet suppresses most of the jitter in detected wrist joints thanks to noise-aware conditioning, making it more accurate while maintaining motion quality.

In summary, our contributions are as follows:
(1) We introduce an egocentric motion representation containing joint ray-depth features that express 2D and 3D observations as subsets of a shared representation, formulating full-body reconstruction as generative inpainting.
(2) We develop Comet, a motion diffusion model with masked, noise-aware conditioning that accommodates varying observation availability and reliability, enforcing clean observations while refining noisy ones.
(3) We show that Comet outperforms prior egocentric methods in both accuracy and motion quality without passing detection jitter into the motion, and 2D body keypoints further improve its accuracy and agreement with the egocentric video.

\section{Related Work}
\label{sec:related}

\paragraph{Egocentric full-body motion estimation.}
Full-body motion estimation from head-mounted devices relies on visual observations, tracked head and hand poses, or a combination of the two. Methods using body-facing cameras typically regress pose from images using models trained on paired data for a specific camera configuration~\cite{mo2cap2,xregopose,unrealego,sceneego,simpleego,egoposeformer,frame}, sometimes with additional rear cameras~\cite{egorear}. Several recent methods incorporate motion priors learned from motion capture datasets to guide reconstruction~\cite{egowholebody,globalegomocap,evapose}. REWIND~\cite{rewind} additionally conditions motion diffusion prior on stereo 2D keypoints and camera poses. 
Three-point tracking methods reconstruct full-body motion from headset and hand poses~\cite{avatarposer,avatarsgrowlegs,bodiffusion}, with extensions that accommodate intermittent hand observations~\cite{hmdnemo,egoposer,rpm,dsposer}.
For forward-facing cameras, EgoEgo~\cite{egoego} and EgoMo3R~\cite{egomo3r} generate motion from the estimated head trajectory, allowing their motion priors to be trained on motion capture alone. EgoAllo~\cite{egoallo} incorporates hand observations through test-time guidance, while OmniEgoCap~\cite{omniegocap} uses wrist poses as a learned, visibility-aware condition with optional guidance. HMD$^2$~\cite{hmd2}, EgoLM~\cite{egolm}, and UniEgoMotion~\cite{uniegomotion} additionally condition on per-frame image features and require paired egocentric video and motion for training. EgoForce~\cite{egoforce} combines imputed head and visible-wrist poses with cross-attention to image features. Complementary approaches, such as DiffusionPoser~\cite{diffusionposer} and OmniPoser~\cite{omniposer}, use body-worn sensors to obtain 3D information about the body. Our approach, Comet, instead operates on geometric observations through a camera-rooted ray-depth representation, accommodating different camera configurations and mixtures of 2D and 3D conditions.

\paragraph{Motion representations.}
The motion representation determines how these observations can constrain the reconstructed body. Motion generation models commonly adopt the pelvis-rooted HumanML3D representation~\cite{humanml3d,mdm,priormdm,omnicontrol}, which combines velocity-based root motion with root-relative joint features. To support spatial control, GMD~\cite{gmd} and CondMDI~\cite{condmdi} use an absolute root, and Kimodo~\cite{kimodo} additionally includes global joint rotations. Many egocentric methods predict joint rotations and recover the body position from the head~\cite{avatarposer,avatarsgrowlegs,bodiffusion,egoposer,rpm,hmd2,egoallo,omniegocap}. UniEgoMotion~\cite{uniegomotion} and EgoMo3R~\cite{egomo3r} use a head-centric representation, while EgoForce~\cite{egoforce} defines motion relative to a device reference point. Comet also roots the skeleton at a virtual camera joint, but it additionally represents each joint by its ray direction and depth from this root. A 3D observation specifies both components, while a 2D detection constrains only the ray, allowing either observation type to be incorporated directly through imputation.

\paragraph{Controllable motion generation.} For controllability, MDM~\cite{mdm} overwrites known components at test time; subsequent methods introduce guidance~\cite{gmd}, project predictions onto linear constraints~\cite{projflow}, or optimize the diffusion noise~\cite{dno,dart}. Other approaches learn to use constraints during training. PriorMDM~\cite{priormdm} fine-tunes a model for each control task, while OmniControl~\cite{omnicontrol} combines a trained control branch with guidance. CondMDI~\cite{condmdi} trains a single denoiser with randomly masked observations imputed into its input and concatenates the masks to identify observed components. Kimodo~\cite{kimodo} scales this approach with a two-stage denoiser. ARDY~\cite{ardy} applies imputation to the explicit root of an autoregressive diffusion model with a latent body representation, while supplying body constraints and their masks as additional inputs. Among masked token models, MMM~\cite{mmm} and MoMask~\cite{momask} preserve the tokens of known frames during both training and inference. MaskControl~\cite{maskcontrol} adds joint-level control through a trained branch and sampling-time logit optimization. RoHM~\cite{rohm} and GENMO~\cite{genmo} similarly formulate motion estimation from video as conditional generation. Comet follows the training-time imputation scheme of CondMDI and Kimodo, using its ray-depth representation to express both 2D and 3D observations as known motion components.

\paragraph{Conditioning on noisy observations.}
Directly enforcing observations becomes problematic when detections are unreliable. RoHM~\cite{rohm} and OmniEgoCap~\cite{omniegocap} train with synthetically perturbed observations but do not provide the perturbation levels to the model. DSPoser~\cite{dsposer} samples hand conditions according to predicted uncertainty, while REWIND~\cite{rewind} concatenates keypoint confidences to the denoiser input, tying the learned conditioning to the detector's confidence estimates. SceneMI~\cite{scenemi} and EgoForce~\cite{egoforce} impute noisy observations above a fixed diffusion-timestep threshold and stop enforcing them below it, using the same threshold for all observations. EgoWholeMocap~\cite{egowholebody} and COIN~\cite{coin} instead account for uncertainty or confidence through timestep-dependent weighting at inference.

Diffusion Forcing~\cite{diffusionforcing} assigns independent noise levels to tokens, allowing unreliable observations to be represented with nonzero noise. EgoForce adopts this formulation with a shared level for all features within a frame, without specifying the reliability of individual observations. StableHand~\cite{stablehand} uses a learned quality signal for each hand's wrist and fingers to condition both a per-channel noise schedule and the denoiser. Comet provides the denoiser with an independent noise level for each observed feature of each joint in each frame during training. At inference, observation errors are mapped to diffusion noise levels using a simple linear mapping. This calibration allows Comet to adapt to different detectors using a small held-out dataset.

\begin{figure*}[ht]
\centering
\includegraphics[width=0.95\textwidth]{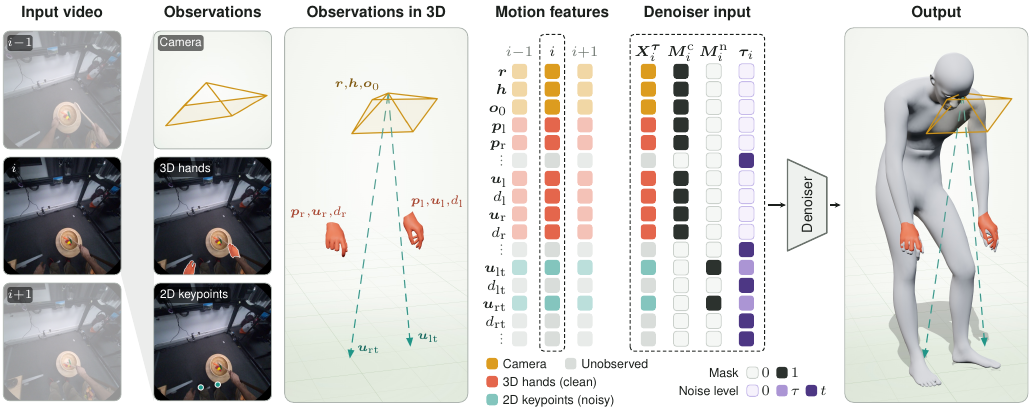}
\caption{
\textbf{Comet overview.}
Comet casts egocentric full-body reconstruction as generative motion inpainting.
From each frame $i$ of the egocentric video, off-the-shelf estimators provide the camera pose, 3D hand poses, and 2D keypoints of visible body joints.
A 2D keypoint gives only a ray direction from the camera, here a dashed arrow to each toe.
The observed features (colored) are written into the noisy motion $\vX^{\vtau}_i$, and Comet generates the remaining ones (gray).
To account for noisy detections, the denoiser also receives the clean and noisy masks $\vM^{\mathrm{c}}_i$ and $\vM^{\mathrm{n}}_i$, and the per-feature noise levels $\vtau_i$.
It then predicts the full-body motion (right).
}
\vspace{-3mm}
\label{fig:overview}
\end{figure*}

\section{Comet}
\label{sec:method}

We first formalize the task (\cref{sec:problem}) and introduce the proposed egocentric motion representation in which every egocentric observation corresponds to a subset of the motion features (\cref{sec:representation,sec:observations}). We then present a diffusion model that conditions on these observations by imputation (\cref{sec:comet}), and extend it to noisy observations (\cref{sec:noise_aware}).

\subsection{Problem Formulation}
\label{sec:problem}

Given an egocentric video $\vI_{1:N} \in \R^{N \x H \x W \x 3}$ of $N$ frames captured by a head-mounted device, we aim to recover the full-body motion of its wearer in a metric, gravity-aligned world frame.
We assume that the camera intrinsics and trajectory are known; the trajectory is typically provided by the device~\cite{projectaria} or can be obtained with off-the-shelf SLAM~\cite{vipe}.
Wrist poses are obtained from hand controllers or from an off-the-shelf hand motion estimator~\cite{hamer,aceegohand}, and 2D keypoints of the visible body joints, obtained from a 2D keypoint detector~\cite{vitpose}.
Note that wrist poses and 2D keypoints are optional and typically available only on a subset of frames when corresponding body parts are visible.
From these inputs, Comet estimates the full-body 3D motion, \ie, the global root trajectory, the local joint rotations, and the body shape $\vbeta$.

\subsection{Egocentric Motion Representation}
\label{sec:representation}

We design a motion representation such that each egocentric observation specifies a subset of its entries, so all observations can be handled by the same conditioning mechanism.

\paragraph{Camera-rooted skeleton.}
Common motion representations root the kinematic skeleton at the pelvis and express the remaining features relative to it. In egocentric video, however, the pelvis is rarely observed, whereas the camera pose is known in every frame. We therefore root the skeleton at the camera. Since the head-mounted camera moves rigidly with the body, we add a virtual camera joint that is rigidly attached to its nearest joint, namely the head for SMPL~\cite{smpl}, and the eye for SOMA~\cite{soma}.
This camera joint serves as the root and is indexed by $j = 0$, and $J$ denotes the number of joints of the extended skeleton. We translate each sequence horizontally such that the root of the first frame lies at the origin, and keep heights unchanged.

\paragraph{Motion features.}
A motion sequence is represented as $\vX \in \R^{N \x D}$, where the features of frame $i$ are
\begin{equation}
    \vx_i = \big(\vr_i,\, \vh_i,\, \vp_i,\, \vu_i,\, \vd_i,\, \vo_i,\, \vv_i,\, \vc_i\, [,\, \vbeta]\big).
    \label{eq:features}
\end{equation}
We omit the frame index $i$ when it is clear from context:
\begin{itemize}
    \item $\vr \in \R^{3}$ is the world position of the root, and $\vh = (\sin\psi, \cos\psi) \in \R^{2}$ is its heading, where $\psi$ is the yaw angle of the root about the gravity axis.
    \item $\vp \in \R^{(J-1) \x 3}$ denotes the positions of the non-root joints, where the horizontal components are expressed relative to the root while the height is kept absolute to facilitate ground contact.
    \item $\vu \in \R^{(J-1) \x 3}$ and $\vd \in \R^{J-1}$ are the ray directions and depths of the non-root joints, \ie, $\vu_j$ is the unit vector from the root towards joint $j$ and $d_j$ is their distance, such that $\vr + d_j \vu_j$ is the world position of joint $j$.
    \item $\vo \in \R^{J \x 6}$ are the global rotations of all joints~\cite{rotation6d}.
    \item $\vv \in \R^{J \x 3}$ are the joint velocities computed from $\vp$.
    \item $\vc \in \{0, 1\}^{4}$ are binary contact labels for ankles and toes.
    \item $\vbeta$ is the optional body shape, which we repeat in every frame for simplicity.
\end{itemize}
The ray-depth features separate the viewing direction of a joint from its distance to the camera. Thus, a 2D observation constrains the ray of a joint without requiring its depth.

\subsection{Observations as Motion Features}
\label{sec:observations}

Egocentric observations are also expressed in the representation above. The observations are collected in a matrix $\vY \in \R^{N \x D}$, together with a binary mask $\vM \in \{0, 1\}^{N \x D}$ that is $1$ for observed entries and $0$ otherwise. Unobserved entries of $\vY$ are set to zero.
After the canonicalization, the camera pose of frame $i$ gives the root position $\vr_i$, the heading $\vh_i$, and the global rotation of the root $\vo_{i,0}$.
For each observed wrist joint $w$, the wrist pose gives its position $\vp_{i,w}$, rotation $\vo_{i,w}$, ray direction $\vu_{i,w}$ and depth $d_{i,w}$.
Since the camera coincides with the root, a 2D keypoint $\vk_{i,j} \in \R^2$ of joint $j$ directly gives its ray direction $\vu_{i,j} = \vR_i\, \pi^{-1}(\vk_{i,j})$, where $\pi^{-1}(\cdot)$ unprojects a pixel to a unit ray in the camera frame using the camera intrinsics, and $\vR_i$ is the camera orientation in the canonicalized world frame. The depth $d_{i,j}$ remains unobserved.
3D and 2D observations therefore differ only in which entries of $\vX$ they specify.

\subsection{Generation with Imputed Observations}
\label{sec:comet}

We model the motion $\vX$ with a diffusion model. The forward process corrupts a clean motion $\vX^0$ as
\begin{equation}
    \vX^{t} = \sqrt{\bar{\alpha}_t}\, \vX^{0} + \sqrt{1 - \bar{\alpha}_t}\, \vepsilon, \qquad \vepsilon \sim \mathcal{N}(\mathbf{0}, \mathbf{I}),
    \label{eq:forward}
\end{equation}
where $t$ is the diffusion timestep and $\bar{\alpha}_t$ is given by the noise schedule. A denoiser $f_\phi$ predicts the clean motion $\hat{\vX}^0$ from the noisy motion $\vX^t$, the timestep $t$, and the observations.

Following~\cite{kimodo}, rather than passing the observations to the denoiser as a separate input, we impute them into the noisy motion at every denoising step:
\begin{equation}
    \tilde{\vX}^{t} = (\mathbf{1} - \vM) \odot \vX^{t} + \vM \odot \vY, \qquad
    \hat{\vX}^{0} = f_\phi\big([\tilde{\vX}^{t}, \vM],\, t\big),
    \label{eq:imputation}
\end{equation}
where $[\cdot, \cdot]$ denotes concatenation along the feature dimension.
Writing the observations directly into the entries they describe enforces them more strongly than providing them as a separate input.
Through training with direct imputation, Comet can generate the remaining features consistently with the sparse and intermittent observations.
As a result, the denoiser alone follows clean observations with sub-centimeter accuracy, whereas prior works~\cite{egoallo,omniegocap} rely on Levenberg–Marquardt optimization after every denoising step. 
We close this small gap with a few plain gradient-descent IK steps on the final sample's joint rotations, which change MPJPE by only a small amount.

\subsection{Generation with Noisy Observations}
\label{sec:noise_aware}

The aforementioned formulation treats observations as exact constraints, since observed entries are overwritten with $\vY$ at every denoising step. This is desirable when the observations come from accurate sources and Comet can be applied directly in such settings.
In many practical settings, however, some observations are estimated from monocular video by off-the-shelf detectors and are therefore noisy and jittery. These artifacts will be directly transferred to the generated motion.
Two simple remedies are both unsatisfactory: i) training with noisy observations prevents the model from following clean observations exactly, ii) smoothing the observations distorts them and can introduce artifacts; for instance, smoothing 2D detections of the feet can cause foot sliding.
We therefore extend the formulation of Comet to a noise-aware variant, in which each observation carries its own diffusion noise level reflecting its reliability, while clean observations are still enforced exactly.

\paragraph{Per-entry noise levels.}
We replace the scalar timestep $t$ with a timestep map $\vtau \in \mathbb{N}^{N \x D}$ that assigns a noise level to every entry of $\vX$, and apply the forward process of \cref{eq:forward} entrywise:
\begin{equation}
    \vX^{\vtau} = \sqrt{\bar{\alpha}_{\vtau}} \odot \vX^{0} + \sqrt{\mathbf{1} - \bar{\alpha}_{\vtau}} \odot \vepsilon,
    \label{eq:forward_ind}
\end{equation}
where $\bar{\alpha}_{\vtau}$ denotes the noise schedule evaluated at each entry of $\vtau$.
During training, a predefined schedule is used to sample the observations and a noise level for each observation.
Unobserved entries share a common global timestep $t$.
Clean observations are assigned level $0$, which reproduces the imputation of \cref{eq:imputation}.
Noisy observations are assigned a level $0 < \tau \leq \min(t, \tau_\text{max})$ where $\tau_\text{max}$ is the maximum level of noise that observation is expected to receive during inference while ensuring that an observation is never noisier than the motion it conditions.
With separate masks $\vM^{\mathrm{c}}$ and $\vM^{\mathrm{n}}$ for clean and noisy observations, the denoiser predicts
\begin{equation}
    \hat{\vX}^{0} = f_\phi\big([\vX^{\vtau}, \vM^{\mathrm{c}}, \vM^{\mathrm{n}}, \vtau]).
    \label{eq:denoiser_ind}
\end{equation}

\paragraph{Calibrated noise levels.}

At inference, each noisy observation is paired with a level $\tau$ that reflects its expected error.
This requires a mapping from the detector output to a noise level, which depends on the detector.
In our experiments, for example, we use a heatmap-based body keypoint detector that outputs a confidence $s_\text{conf}$ for each keypoint.
We map the confidence $s_\text{conf}$ and the jitter $s_\text{jitter}$ of the keypoint to an expected pixel error $\sigma$ with $\sigma^2 = \lambda_\text{conf} \exp(-s_\text{conf}) + \lambda_\text{jitter}\, s_\text{jitter}$, where $\lambda_\text{conf}$ and $\lambda_\text{jitter}$ are fitted on a held-out validation set of the detector.
We then map the pixel error to the noise level $\tau$ of the corresponding ray features with $\sqrt{{(1 - \bar{\alpha}_\tau)}/{\bar{\alpha}_\tau}} = \sigma$.
More details are provided in the supplementary material.
During sampling, a noisy observation with mapped level $\tau$ conditions the denoising steps with $t \geq \tau$ and is released for $t < \tau$, where the motion estimate is already less noisy than observation.
We show that Comet is not sensitive to the exact mapping and works well with such a heuristic one.

\subsection{Training}
\label{sec:training}

\paragraph{Sampling observations.}
During training, we sample observation masks per clip that imitate the inputs at test time: the camera root on most frames, and the wrists and body-joint rays on random temporal spans.
Position, rotation, ray direction, and depth are masked independently, so a single model handles any combination of 3D and 2D observations.
All observations are dropped with probability $0.1$, which preserves the unconditional prior and enables classifier-free guidance~\cite{cfg}.
Each observation is independently corrupted to a randomly sampled timestep up to $\tau_\text{max}$.
More details are provided in the supplementary material.

\vspace{-3mm}
\paragraph{Progressive training.}
Comet is trained in three stages, each initialized from the previous one.
Following~\cite{kimodo}, we first pretrain the denoiser for text-to-motion generation in our representation, conditioned on a sentence embedding~\cite{llm2vec}, to learn a general motion prior.
We then fine-tune it for inpainting by appending the mask $\vM$ to the input with zero-initialized weights, so that the model initially behaves exactly like the pretrained one.
The text condition is dropped from this stage on and is not needed at inference.
Finally, we append $\vM^{\mathrm{n}}$ and $\vtau$ in the same way and train with noisy observations, increasing $\tau_\text{max}$ linearly from $0$ so that the observations become progressively noisier.

\vspace{-3mm}
\paragraph{Loss.}
The denoiser is trained with
\begin{align}
    \mathcal{L} &= \mathcal{L}_\text{rec} + \lambda_\text{FK}\, \mathcal{L}_\text{FK} + \lambda_\text{ray}\, \mathcal{L}_\text{ray}, \\
    \mathcal{L}_\text{FK} &= \textstyle\sum_j \| \mathrm{FK}_j(\hat{\vo}, \hat{\vbeta}) - \mathrm{FK}_j(\vo, \vbeta) \|_2, \\
    \mathcal{L}_\text{ray} &= \textstyle\sum_j \| \hat{d}_j \hat{\vu}_j - d_j \vu_j \|_2,
    \label{eq:loss}
\end{align}
averaged over frames for all stages.
$\mathcal{L}_\text{rec}$ is a weighted smooth-$\ell_1$ denoising loss between $\hat{\vX}^0$ and $\vX^0$~\cite{kimodo}.
$\mathcal{L}_\text{FK}$ keeps the predicted rotations consistent with the joint positions via forward kinematics, and $\mathcal{L}_\text{ray}$ measures ray-depth errors in meters, which weights a direction error by the depth of the joint.

\begin{table*}[ht]
\centering
\caption{Comparison on motion-capture benchmarks with clean observations.
}
\vspace{-3mm}
\label{tab:clean_table}
\footnotesize
\setlength{\tabcolsep}{4.0pt}
\ra{1.2}
\begin{tabular}{l*{8}{c}c*{8}{c}}
\toprule
& \multicolumn{8}{c}{Bones Seed~\cite{bonesseed}} & & \multicolumn{8}{c}{AMASS~\cite{amass}} \\
\cmidrule(lr){2-9} \cmidrule(lr){11-18}
& \multicolumn{2}{c}{Body} & \multicolumn{2}{c}{Wrist} & \multicolumn{2}{c}{Camera} & &
& & \multicolumn{2}{c}{Body} & \multicolumn{2}{c}{Wrist} & \multicolumn{2}{c}{Camera} & & \\
\cmidrule(lr){2-3} \cmidrule(lr){4-5} \cmidrule(lr){6-7} \cmidrule(lr){11-12} \cmidrule(lr){13-14} \cmidrule(lr){15-16}
\multirow{2}{*}{Method}
& MPJPE & reproj. & pos. & rot. & pos. & rot. & &
& & MPJPE & reproj. & pos. & rot. & pos. & rot. & & \\
& mm$\downarrow$ & px$\downarrow$ & mm$\downarrow$ & deg$\downarrow$ & mm$\downarrow$ & deg$\downarrow$
  & \stackhead{Foot}{skate}{cm/s$\downarrow$} & \stackhead{Self-}{pene.}{cm$^3\downarrow$}
& & mm$\downarrow$ & px$\downarrow$ & mm$\downarrow$ & deg$\downarrow$ & mm$\downarrow$ & deg$\downarrow$
  & \stackhead{Foot}{skate}{cm/s$\downarrow$} & \stackhead{Self-}{pene.}{cm$^3\downarrow$} \\
\midrule
\multicolumn{18}{l}{\textit{Camera + wrists}} \\
EgoAllo~\cite{egoallo}       & 109.2 & 82.2 & 0.8 & 0.4 & \textbf{0.0} & \textbf{0.0} & 18.41 & 154.6
                             & & 72.7 & 61.3 & 0.6 & 0.3 & \textbf{0.0} & \textbf{0.0} & 19.71 & 43.2 \\
OmniEgoCap~\cite{omniegocap} & 100.1 & 80.3 & 30.3 & 5.7 & 8.5 & 4.7 & 22.12 & 68.1
                             & & 69.5 & 63.1 & 30.9 & 4.7 & 6.1 & 3.4 & 25.33 & 12.2 \\
Comet-B (SMPL)               & 81.8 & 68.9 & 0.6 & \textbf{0.0} & \textbf{0.0} & \textbf{0.0} & 9.37 & 65.8
                             & & \textbf{38.1} & \textbf{37.9} & 0.5 & \textbf{0.0} & \textbf{0.0} & \textbf{0.0} & 10.66 & 15.3 \\
Comet-B (SOMA)               & 46.4 & 43.7 & \textbf{0.1} & \textbf{0.0} & \textbf{0.0} & \textbf{0.0} & 5.91 & 16.3
                             & & 82.6 & 66.8 & 0.2 & \textbf{0.0} & \textbf{0.0} & \textbf{0.0} & \textbf{6.94} & 6.6 \\
Comet-L (SOMA)               & \textbf{27.8} & \textbf{29.5} & \textbf{0.1} & \textbf{0.0} & \textbf{0.0} & \textbf{0.0} & \textbf{5.04} & \textbf{15.5}
                             & & 73.9 & 56.8 & \textbf{0.1} & \textbf{0.0} & \textbf{0.0} & \textbf{0.0} & 7.47 & \textbf{2.9} \\
\midrule
\multicolumn{18}{l}{\textit{Camera + wrists + 2D body keypoints}} \\
Comet-B (SMPL)               & 77.6 & 35.3 & 0.6 & 0.0 & 0.0 & 0.0 & 8.32 & 62.4
                             & & 35.5 & 17.9 & 0.5 & 0.0 & 0.0 & 0.0 & 10.08 & 12.6 \\
Comet-B (SOMA)               & 41.5 & 13.7 & 0.1 & 0.0 & 0.0 & 0.0 & 5.64 & 17.6
                             & & 72.6 & 12.5 & 0.2 & 0.0 & 0.0 & 0.0 & 7.82 & 6.2 \\
Comet-L (SOMA)               & 24.9 & 11.4 & 0.1 & 0.0 & 0.0 & 0.0 & 5.06 & 15.1
                             & & 66.4 & 12.5 & 0.1 & 0.0 & 0.0 & 0.0 & 8.09 & 3.0 \\
\bottomrule
\end{tabular}
\end{table*}

\begin{table*}[t]
\centering
\vspace{-1mm}
\caption{Comparison on real-world benchmarks with detected observations.
}
\vspace{-3mm}
\label{tab:real_table_all}
\footnotesize
\setlength{\tabcolsep}{3.6pt}
\ra{1.2}
\begin{tabular}{l*{8}{c}c*{8}{c}}
\toprule
& \multicolumn{8}{c}{Ego-Exo4D~\cite{egoexo4d}} & & \multicolumn{8}{c}{OmniEgoDB~\cite{omniegocap}} \\
\cmidrule(lr){2-9} \cmidrule(lr){11-18}
& \multicolumn{2}{c}{Body} & \multicolumn{2}{c}{Wrist} & \multicolumn{2}{c}{Camera} & &
& & \multicolumn{2}{c}{Body} & \multicolumn{2}{c}{Wrist} & \multicolumn{2}{c}{Camera} & & \\
\cmidrule(lr){2-3} \cmidrule(lr){4-5} \cmidrule(lr){6-7} \cmidrule(lr){11-12} \cmidrule(lr){13-14} \cmidrule(lr){15-16}
\multirow{2}{*}{Method}
& MPJPE & reproj. & pos. & jerk & pos. & rot. & &
& & MPJPE & reproj. & pos. & jerk & pos. & rot. & & \\
& mm$\downarrow$ & px$\downarrow$ & mm$\downarrow$ & m/s$^3\downarrow$ & mm$\downarrow$ & deg$\downarrow$
  & \stackhead{Foot}{skate}{cm/s$\downarrow$} & \stackhead{Self-}{pene.}{cm$^3\downarrow$}
& & mm$\downarrow$ & px$\downarrow$ & mm$\downarrow$ & m/s$^3\downarrow$ & mm$\downarrow$ & deg$\downarrow$
  & \stackhead{Foot}{skate}{cm/s$\downarrow$} & \stackhead{Self-}{pene.}{cm$^3\downarrow$} \\
\midrule
\multicolumn{18}{l}{\textit{Camera + detected wrists}} \\
EgoAllo~\cite{egoallo}       & 164.7 & 84.5 & 156.8 & 231 & \textbf{0.0} & \textbf{0.0} & 20.21 & 169.3
                             & & 135.7 & 118.5 & 155.1 & 295 & \textbf{0.0} & \textbf{0.0} & 18.86 & 147.8 \\
OmniEgoCap~\cite{omniegocap} & 156.8 & 85.0 & 146.8 & 196 & 13.1 & 7.1 & 31.42 & 68.1
                             & & 124.6 & 125.4 & 144.4 & 271 & 7.5 & 4.2 & 25.37 & 35.9 \\
Comet-B (SMPL)               & \textbf{132.9} & 84.8 & \textbf{141.1} & \textbf{50} & \textbf{0.0} & \textbf{0.0} & 8.64 & 43.3
                             & & \textbf{106.0} & 106.8 & \textbf{131.1} & \textbf{41} & \textbf{0.0} & \textbf{0.0} & 6.95 & 37.1 \\
Comet-B (SOMA)               & 145.9 & 89.5 & 147.6 & 53 & \textbf{0.0} & \textbf{0.0} & \textbf{5.67} & \textbf{20.0}
                             & & 119.5 & 103.0 & 149.2 & 43 & \textbf{0.0} & \textbf{0.0} & \textbf{5.57} & 23.0 \\
Comet-L (SOMA)               & 138.5 & \textbf{78.5} & 146.6 & 63 & \textbf{0.0} & \textbf{0.0} & 5.73 & 22.5
                             & & 116.6 & \textbf{99.7} & 141.4 & 47 & \textbf{0.0} & \textbf{0.0} & 7.78 & \textbf{14.8} \\
\midrule
\multicolumn{18}{l}{\textit{Camera + detected wrists + detected 2D body keypoints}} \\
Comet-B (SMPL)               & 122.9 & 63.8 & 141.5 & 50 & 0.0 & 0.0 & 9.38 & 45.6
                             & & 103.4 & 78.3 & 130.7 & 41 & 0.0 & 0.0 & 6.98 & 35.9 \\
Comet-B (SOMA)               & 125.1 & 51.9 & 148.4 & 54 & 0.0 & 0.0 & 6.18 & 30.0
                             & & 114.5 & 69.2 & 149.2 & 43 & 0.0 & 0.0 & 6.01 & 24.8 \\
Comet-L (SOMA)               & 122.3 & 52.6 & 147.2 & 64 & 0.0 & 0.0 & 6.16 & 23.7
                             & & 112.9 & 69.6 & 142.0 & 48 & 0.0 & 0.0 & 8.17 & 16.3 \\
\bottomrule
\end{tabular}
\vspace{-3mm}
\end{table*}

\section{Experiments}

\paragraph{Models.}
We train Comet for SMPL~\cite{smpl} on AMASS~\cite{amass} with HumanML3D~\cite{humanml3d} texts, and on Rigplay~1~\cite{bonesrp01} retargeted to a fixed-shape SOMA~\cite{soma} skeleton.
The SMPL model also infers the body shape.
We use the two-stage transformer of Kimodo~\cite{kimodo} with one token per frame.
Comet-B has 8 transformer layers of width 512 per denoiser stage (58M parameters), and Comet-L has 16 layers of width 1024 (286M).
Like both baselines, Comet-B (SMPL) is trained on AMASS and adapts to the wearer's shape, making it the most direct comparison.

\vspace{-3mm}
\paragraph{Baselines.}
We compare with EgoAllo~\cite{egoallo} and OmniEgoCap~\cite{omniegocap} using their released checkpoints, with the same camera trajectory and wrist observations as Comet.
Neither accepts 2D keypoints.

\vspace{-3mm}
\paragraph{Metrics.}
All metrics are computed in the world frame without alignment.
MPJPE measures overall accuracy on the body joints that all skeletons define.
Camera position and rotation errors measure how faithfully a method follows the given camera trajectory.
Wrist position and rotation errors are measured against the ground truth on every frame.
With clean observations, they measure how faithfully a method follows its wrist inputs.
With detected wrist observations, they largely reflect the errors from detection.
Following detected wrists exactly would copy their jitter, so with detected wrists we also report wrist jerk.
Body reprojection error measures whether the reconstruction agrees with what the egocentric camera sees, as the 2D error of the visible body joints.
Foot skate is the horizontal speed of feet when they are touching the floor.
Self-penetration is the overlap volume between body parts not connected by a joint, averaged over frames.

\vspace{-3mm}
\paragraph{Implementation details.}
Models are trained on clips of up to 10\,s at 30\,fps with $\lambda_\text{FK}{=}5$ and $\lambda_\text{ray}{=}1$; other training details are in the supplementary material.
At inference, we use EMA weights, 100 DDIM steps~\cite{ddim}, classifier-free guidance~\cite{cfg} with weight $2$, and MultiDiffusion~\cite{multidiffusion} for sequences longer than 10\,s.
The IK optimization runs 100 gradient steps on the joint rotations and is applied only on clean observations.

\subsection{Simulated Observations on Motion Capture}

\paragraph{Benchmarks.}
We first evaluate with clean observations simulated from motion capture.
We sample 200 test sequences from Bones Seed~\cite{bonesseed,kimodo} and 250 from AMASS~\cite{amass}, excluding static motions.
All methods observe the camera trajectory and the wrist poses in every frame.
Comet is additionally evaluated with 2D keypoints of the body joints visible in a simulated egocentric camera ($512{\x}512$ pixels, 150\,px focal length).

\paragraph{Results.}
\Cref{tab:clean_table} shows that, with camera and wrist observations, Comet-B (SMPL) outperforms both baselines in MPJPE, body reprojection error, and foot skate on both benchmarks.
It reduces MPJPE by $18$\% on Bones Seed and $45$\% on AMASS, and roughly halves foot skate.
Since the observations are imputed at every denoising step, Comet follows them exactly while its prior completes the rest of the body.
EgoAllo's denoiser is not trained to follow the hands and instead enforces them by guidance optimization after every denoising step. As a result, its wrists are accurate, but its motion often shows unnatural balance and frequent hand-body penetration.
OmniEgoCap conditions its denoiser on the wrists and camera, but conditioning alone does not ensure that they are followed. Even with guidance optimization on exact observations, its generated motion shows large errors in following wrist and camera.
On Bones Seed, whose ground truth uses their skeleton, the SOMA models are the most accurate, and Comet-L (SOMA) reaches $27.8$\,mm MPJPE.
On AMASS, their MPJPE is higher than that of the baselines, because their single body shape cannot match each subject.
They nevertheless produce the lowest foot skate and penetration.
Adding 2D keypoints reduces the body reprojection error of every Comet model by $50$\%--$80$\%.
Although the keypoints leave joint depth unobserved, they also reduce MPJPE by $2.6$--$10$\,mm.

\subsection{Detected Observations on Real-World Video}

\paragraph{Benchmarks.}
We next evaluate on real-world egocentric videos with detected observations.
OmniEgoDB~\cite{omniegocap} is recorded with Project Aria glasses~\cite{projectaria}, a Quest headset, or a head-mounted GoPro, with ground-truth motion from an Xsens motion-capture suit.
We also use Ego-Exo4D~\cite{egoexo4d}, which includes skilled activities such as cooking, sports, and music recorded with Aria glasses. We use the motion fits provided by EE4D-Motion~\cite{uniegomotion} as pseudo ground-truth motion annotations.
From its validation set, we exclude takes with low quality or static motion, and sample 250 segments uniformly across scenarios and sites.
Both datasets provide camera trajectory from their visual-inertial SLAM which we use for our experiments.

\vspace{-3mm}
\paragraph{Detections and noise levels.}
On OmniEgoDB, the wrists come from each device's own tracking: the Aria and Quest hand tracking, and HaWoR~\cite{hawor} on the GoPro video.
On Ego-Exo4D, we estimate them with the video-based ACE-Ego-Hand~\cite{aceegohand}.
Together, these span a range of tracking accuracies, from relatively accurate Aria estimates to noisy, jittery HaWoR predictions.
For 2D body keypoints, we fine-tune ViTPose~\cite{vitpose} on synthetic egocentric images~\cite{xregopose,groundedexo2ego}.
The Quest sequences have no video, so they receive no keypoints and are excluded from the body reprojection error.
Keypoints are assigned the calibrated noise levels according to \cref{sec:noise_aware}.
The wrist trackers report no confidence, so we predict the error of each wrist from the jitter of its track.

\begin{figure}[t]
\centering
\includegraphics[width=0.96\linewidth]{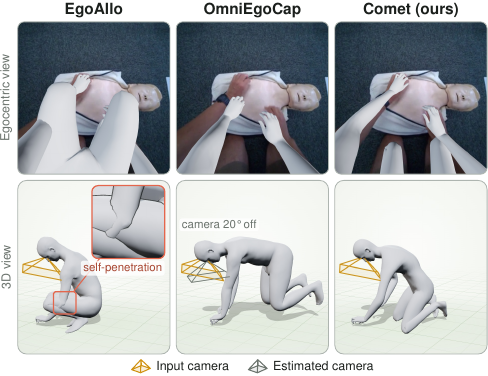}
\vspace{-3mm}
\caption{
\textbf{Qualitative comparison on Ego-Exo4D.}
All methods receive the same camera trajectory and detected wrists, and Comet also uses detected 2D body keypoints.
}
\vspace{-3mm}
\label{fig:qualitative}
\end{figure}

\vspace{-3mm}
\paragraph{Results.}
\Cref{tab:real_table_all} shows that, with the camera and detected wrists, every Comet model achieves lower MPJPE than both baselines.
Wrist position errors are high for every method because of the detections' own error.
The detected wrists are also jittery, and the baselines' guidance pulls the wrists toward every detection, passing much of this jitter to the motion.
Comet's noise-aware conditioning suppresses most of this jitter, and its prior corrects the detections instead of copying them. As a result, Comet-B (SMPL) achieves the lowest wrist position error on both benchmarks.
Its motion is also more physically plausible, with less than half the foot skate of either baseline and generally less self-penetration.
Adding detected 2D keypoints further reduces the body reprojection error of every Comet model by $25$--$42$\%, and MPJPE by $10$--$21$\,mm on Ego-Exo4D and $3$--$5$\,mm on OmniEgoDB.
Although the detections are noisy and intermittent, Comet's noise-aware design improves accuracy and alignment with the input video while largely maintaining motion quality.
Qualitative comparisons on Ego-Exo4D are shown in \Cref{fig:qualitative}.

\subsection{Ablation Studies}
\label{sec:ablation}

\Cref{tab:clean_table,tab:real_table_all} already show the benefit of 2D keypoints through the ray-depth features.
\Cref{tab:ablation_clean} ablates Comet-B (SOMA) on Bones Seed and AMASS with clean camera, wrist, and 2D keypoint observations.
Without text-to-motion pretraining, Comet is less accurate and has more foot skate, showing that the prior learned from text-to-motion provides a better initialization.
Using a single mask for both clean and noisy observations likewise reduces accuracy and increases foot skate on these clean inputs.
Without the final optimization, the denoiser alone already follows the wrists with sub-centimeter accuracy, and the optimization closes this gap while leaving MPJPE and foot skate nearly unchanged.

\Cref{tab:ablation_noise} evaluates the noise-aware design on the real benchmarks with detected wrists and keypoints.
Without noise-aware training, the model takes every detection as clean.
It is only slightly less accurate, but it copies the wrists' jitter into the motion, and its foot skate rises by over $2$\,cm/s.
We also scale the noise levels given to Comet at test time.
Underestimating the noise (blue) makes it follow the detections more closely: the reprojection error on Ego-Exo4D falls, but more detection noise reaches the motion and foot skate rises.
Overestimating it (orange) shifts the balance toward the motion prior, which skates less but drifts from the image.
However, these changes are not catastrophic despite a 16-fold range of scales, which shows that Comet does not need an exact noise estimate -- a heuristic mapping is sufficient.

\begin{table}[t]
\centering
\caption{Ablation on Bones Seed / AMASS.}
\vspace{-3mm}
\label{tab:ablation_clean}
\footnotesize
\setlength{\tabcolsep}{3pt}
\ra{1.2}
\begin{tabular}{l*{3}{c}}
\toprule
\multirow{2}{*}{Method} & MPJPE & Wrist pos. & Foot skate \\
& mm$\downarrow$ & mm$\downarrow$ & cm/s$\downarrow$ \\
\midrule
Comet-B (SOMA)                       & \textbf{41.5} / \textbf{72.6} & \textbf{0.1} / 0.2          & \textbf{5.64} / \textbf{7.82} \\
\quad w/o text-to-motion pretraining & 47.8 / 75.6                   & \textbf{0.1} / \textbf{0.1} & 6.19 / 9.89 \\
\quad w/o separate clean/noisy masks & 48.1 / 75.7                   & 0.2 / 0.2                   & 6.02 / 9.23 \\
\quad w/o IK optimization         & 42.1 / 73.0                   & 4.7 / 5.3                   & 5.65 / 7.83 \\
\bottomrule
\end{tabular}
\vspace{-1mm}
\end{table}

\begin{table}[t]
\centering
\caption{Ablation of the noise-aware design on OmniEgoDB / Ego-Exo4D with detected wrists and 2D keypoints.
(top) Training with noisy observations. (bottom) Scaling test-time noise estimates with
\protect\colorbox[HTML]{DDEBF7}{overconfident} and \protect\colorbox[HTML]{FFD9B3}{underconfident} noise levels.
}
\vspace{-3mm}
\label{tab:ablation_noise}
\footnotesize
\setlength{\tabcolsep}{3pt}
\ra{1.2}
\begin{tabular}{l*{3}{c}}
\toprule
\multirow{2}{*}{Method} & MPJPE & Wrist jerk & Foot skate \\
& mm$\downarrow$ & m/s$^3\downarrow$ & cm/s$\downarrow$ \\
\midrule
Comet-B (SOMA)                 & \textbf{114.5} / \textbf{125.1} & \textbf{43} / \textbf{54} & \textbf{6.01} / \textbf{6.18} \\
\quad w/o noise-aware training & 117.5 / 128.8 & 307 / 132 & 8.32 / 8.29 \\
\bottomrule
\end{tabular}

\vspace{4pt}
\begin{tabular}{l*{3}{c}}
\toprule
Noise Scale & MPJPE (mm)$\downarrow$ & Body reproj. (px)$\downarrow$ & Foot skate (cm/s)$\downarrow$ \\
\midrule
\rowcolor[HTML]{DDEBF7}
$\times 0.25$     & 120.2 / 127.4 & 66.9 / 42.5  & 6.60 / 7.67 \\
\rowcolor[HTML]{DDEBF7}
$\times 0.5$      & 117.2 / 122.7 & 66.1 / 42.1  & 6.32 / 7.12 \\
$\times 1$ (ours) & 114.5 / 125.1 & 69.2 / 51.9  & 6.01 / 6.18 \\
\rowcolor[HTML]{FFD9B3}
$\times 2$        & 117.9 / 146.2 & 98.8 / 89.4  & 5.72 / 5.67 \\
\rowcolor[HTML]{FFD9B3}
$\times 4$        & 118.5 / 145.9 & 102.1 / 89.5 & 5.72 / 5.67 \\
\bottomrule
\end{tabular}
\vspace{-3mm}
\end{table}

\section{Conclusion \& Future Work}
\label{sec:conclusion}

We presented Comet, a motion diffusion model that casts egocentric full-body reconstruction as generative inpainting in a camera-rooted ray-depth representation, where 2D and 3D observations specify subsets of the motion features. Its noise-aware masked conditioning follows clean observations exactly while refining noisy ones through the learned motion prior, yielding more accurate and more plausible motion than prior works.
However, since Comet sees the detections but not the images, it cannot correct systematic errors that remain consistent with plausible motion, such as a biased wrist depth.
Future work could further constrain the unobserved body by conditioning on the surrounding 3D scene and by jointly modeling the body with the 3D objects it manipulates.
Since Comet works with off-the-shelf detectors on any calibrated camera, it benefits directly as these detectors improve.
We believe it will serve both as a drop-in tool for annotating egocentric data with high-quality full-body motion, for humans and humanoids alike, providing a strong foundation for future research in egocentric vision.

\newpage
\section*{LLM Usage Statement}
We used ChatGPT for language polishing and LaTeX formatting, and Claude Code to write and refine 3D rendering code used to produce figures, including adjustments to scene setup, lighting, and material settings. The authors take full responsibility for the content and accuracy of the final manuscript.

\clearpage
\setcounter{page}{1}
\maketitlesupplementary

\appendix
\setcounter{table}{0}
\setcounter{figure}{0}
\setcounter{equation}{0}
\renewcommand{\thetable}{S\arabic{table}}
\renewcommand{\thefigure}{S\arabic{figure}}
\renewcommand{\theequation}{S\arabic{equation}}

\section{Implementation Details}

\paragraph{Skeletons and features.}
Following Kimodo~\cite{kimodo}, the SOMA models use a reduced 30-joint SOMA skeleton~\cite{soma} with a fixed body shape and without finger joints.
The SMPL model uses the 22 body joints of SMPL-H~\cite{mano}, and its features additionally contain the 10 shape coefficients $\vbeta$ of the gender-neutral body.
Both skeletons have a camera joint at the left eye.
After inference, the predicted wrist motion is combined with the detected hand articulation to obtain the final full-body motion.
The contact labels $\vc$ mark an ankle or toe as in contact when it is both close to the floor and not moving.
All features are standardized with the statistics of the training set.

\paragraph{Denoiser.}
We adopt the two-stage transformer of Kimodo~\cite{kimodo}: the first stage predicts the root features $(\vr, \vh)$ from the noisy motion, and the second stage predicts the remaining features given this root.
Each stage is a transformer encoder with one token per frame, 8 attention heads, a feed-forward width of 2048, and QK normalization~\cite{qknorm} for stable bf16 training.
Comet-B has 8 layers of width 512 per stage, and Comet-L has 16 layers of width 1024.
The masks and, for the noise-aware model, the normalized noise levels $\vtau$ are concatenated with the motion features of each frame before the input projection.
We use $1000$ diffusion steps with a cosine noise schedule, and the denoiser predicts the clean motion $\hat{\vX}^0$.
During text-to-motion pretraining, the denoiser is conditioned on LLM2Vec~\cite{llm2vec} embeddings of the text.

\paragraph{Data.}
The SOMA models are trained on Rigplay~1~\cite{bonesrp01} retargeted to the SOMA skeleton, and use its text descriptions for pretraining.
The SMPL model is trained on AMASS~\cite{amass}, and uses the HumanML3D~\cite{humanml3d} captions for pretraining.
For AMASS, we fit a neutral SMPL-H body to each subject's gendered body and retarget the motion onto it, correcting the root and the feet so that planted feet stay in place~\cite{ardy}.
Training clips are random crops of up to 10\,s at 30\,fps, rotated to a random heading and translated to place the camera root above the origin.

\paragraph{Sampling observations during training.}
All observations are dropped for 10\% of the clips to enable classifier-free guidance.
In the remaining clips, the camera is observed on a random 70--100\% of the frames, leaving a few short gaps.
Each wrist is observed on a random set of temporal spans covering 2--100\% of the frames, which mimics a hand that enters and leaves the field of view.
An observed wrist always provides its ray, while its position and depth are provided on each of these frames with probability $0.5$, and its rotation in half of the clips.
The elbows, hips, knees, ankles, and toes are each observed in 40\% of the clips, on random spans, and provide only their rays.
Joints are observed only on frames where the camera is observed.

\paragraph{Noise-aware training.}
All wrist observations of a clip are either clean or noisy, since they come from one hand tracker, and likewise for all body rays, which come from one keypoint detector.
Wrists are noisy in 50\% of the clips and body rays in 80\%.
Each noisy observation receives its own level per frame, drawn uniformly up to $\min(t, \tau_\text{max})$, where $\tau_\text{max}$ increases linearly from $0$ to $300$ over the first 100k steps.

\paragraph{Optimization.}
The reconstruction loss $\mathcal{L}_\text{rec}$ weights the root position, joint positions, and global rotations by $10$, velocities by $3$, contacts by $4$, the heading by $2$, and the ray-depth features by $1$.
It is computed on all features, including the observed ones.
All models are trained with AdamAtan2~\cite{adamatan2} without weight decay, using bf16 mixed precision, gradient clipping, and an exponential moving average (EMA) of the weights with decay $0.995$, updated every 10 steps.
The Comet-B models are trained for 400k steps in each of the three stages with a batch size of 1024 on 8 A100 GPUs and a learning rate of $5{\times}10^{-5}$.
Comet-L is trained for 500k steps in each stage with a batch size of 2048 on 16 A100 GPUs and a learning rate of $2{\times}10^{-5}$.
Each stage is initialized from the EMA weights of the previous stage, and the input weights of the newly appended channels are initialized to zero.
Dropout is $0.1$ during pretraining and disabled afterwards.

\paragraph{Inference.}
We sample with 100 DDIM steps~\cite{ddim} using the EMA weights and classifier-free guidance~\cite{cfg} with weight $2$. Comet requires no text input at inference.
A noisy observation $\vy$ with level $\tau$ enters the model as $\sqrt{\bar{\alpha}_\tau}\, \vy$, matching the input seen during training.
For the SMPL model, every denoising step replaces the predicted $\vbeta$ of each frame with their mean over the sequence, so that the sequence keeps a single body shape.
Sequences longer than 10\,s are sampled with MultiDiffusion~\cite{multidiffusion} over overlapping 300-frame windows with a stride of 150 frames.
With clean observations, the final sample is refined by 100 gradient-descent steps on the joint rotations that pull the wrists toward their observed positions and rays.
This takes less than 0.3\,s for 300 frames, whereas the baselines run a Levenberg--Marquardt optimization after \textit{every} denoising step.

\paragraph{Floor and camera placement.}
The fixed-shape skeleton of Comet (SOMA) cannot follow a wearer who is much taller than itself.
We therefore raise the input floor for Comet (SOMA) wherever the camera stays out of its reach for at least one second.
Comet (SMPL) generates the wearer's body shape and does not need this.
Although our models are trained with the camera at the left eye, the root trajectory and the 3D observations can be transformed to the left eye whenever the camera is rigidly attached at a known offset from it.
This is not possible for the rays of 2D detections, but each ray can be approximately re-aimed from the eye through the point on the camera ray at the joint's mean depth, which is available from the dataset statistics used for input normalization.

\paragraph{Calibrating noise levels of detections.}
Given the expected error $\sigma$ of an observation in its own units (pixels for a keypoint, meters or degrees for a wrist), we propagate it through the motion representation and the feature normalization to obtain a standard deviation $\tilde\sigma$ in the normalized feature space.
The level $\tau$ is the nearest diffusion step at which the noise-to-signal ratio matches this deviation, $\sqrt{(1 - \bar{\alpha}_\tau) / \bar{\alpha}_\tau} = \tilde\sigma$.
Observations whose level exceeds $\tau_\text{max}$ are discarded.
As shown in our ablation (Tab.~4 of the main paper), the model is robust to changes in this calibration over a 4-fold range, from $\times 0.5$ to $\times 2$.

Our keypoint detector is ViTPose~\cite{vitpose} fine-tuned on synthetic egocentric images from xR-EgoPose~\cite{xregopose} and Grounded-Exo2Ego~\cite{groundedexo2ego}, and it runs independently on each undistorted frame.
As described in Sec.~3.5 of the main paper, the confidence $s_\text{conf}$ and the jitter $s_\text{jitter}$ of each keypoint are mapped to an expected pixel error with $\sigma^2 = \lambda_\text{conf} \exp(-s_\text{conf}) + \lambda_\text{jitter}\, s_\text{jitter}$, where the constants are fitted on the detector's own validation set.

For the wrists, some hand trackers report only the uncertainty of the hand detection~\cite{egohand}, and others report no uncertainty at all~\cite{aceegohand}.
For these, we replace the confidence term of the keypoint mapping with a constant offset and predict the error of each wrist from the jitter $s_\text{jitter}$ of its track alone, as $\sigma^2 = \lambda_\text{offset} + \lambda_\text{jitter}\, s_\text{jitter}$, with constants fitted on HOT3D~\cite{hot3d}.

\section{Evaluation}
\label{sec:supp_eval}

\paragraph{Mocap benchmarks with simulated observations.}
We draw 200 segments from the Bones Seed~\cite{bonesseed} test set~\cite{kimodo}, with at most one per take and three per content type.
They cover locomotion and loco-manipulation, such as walking, turning, carrying objects, and opening doors, as well as in-place manipulation and gestures.
We sample 250 segments from the unseen test sequences of AMASS~\cite{amass} with gendered SMPL-H bodies, after removing motions shorter than 3\,s, treadmill and climbing motions, and overly static motions.
Predictions are compared directly with the ground truth on each subject's own gendered SMPL-H body, without retargeting it to the neutral model.
On both benchmarks, the camera is placed at the left eye with the orientation of the head, and the wrist poses are given on every frame.
The simulated camera has a $512{\x}512$ image with a 150\,px focal length, a field of view of about $120^\circ$.
Only the joints inside the camera view are given to Comet as 2D keypoints and used for the 2D metrics.
Since these motions are dominated by locomotion, the wrists are in view on only 18\% of the Bones Seed frames and 11\% of the AMASS frames.

\paragraph{Real-world benchmarks with noisy observations.}
No real-world egocentric dataset provides \textit{accurate} ground-truth motion, so we use two datasets with pseudo ground truth.
The motion annotations of other datasets, such as Nymeria~\cite{nymeria}, are too inaccurate for the level of accuracy we evaluate, with frequent foot--floor penetration and unnatural artifacts.
Even the pseudo ground truth of the two benchmarks we use is noisy: for example, their ground-truth motions have foot skate above 20\,cm/s.

Ego-Exo4D~\cite{egoexo4d} provides pseudo ground-truth motion through EE4D-Motion~\cite{uniegomotion}.
We draw 250 segments from its validation and test splits, spanning seven scenarios: cooking, bike repair, basketball, soccer, COVID test, CPR, and music.
We discard overly static motions and motions with unreliable pseudo ground truth, characterized by factors such as too few exocentric views for reliable fitting, large temporal jitter, disagreement between the fitted head and the Aria trajectory, or unnatural foot--floor contact.
The camera trajectory is the pose of the Aria RGB camera, and the floor height is estimated from the SLAM point cloud, following EgoAllo~\cite{egoallo}.
Detections and 2D metrics use undistorted $512{\x}512$ frames with a 200\,px focal length.

OmniEgoDB~\cite{omniegocap} contains long recordings of four subjects performing daily activities in offices, apartments, and outdoors, captured with different egocentric devices, which makes it a diverse testbed for real-world use.
We use 42 of its 50 recordings, captured with Aria glasses (17), a head-mounted GoPro (16), or a Quest headset (9), and remove 8 recordings whose floor estimates are too unreliable to evaluate foot contact (mainly due to steps or slopes).
The ground-truth motion comes from an Xsens inertial suit.
Only the Aria and GoPro sequences have video, so detected keypoints and 2D metrics cover only these 33 sequences.

\paragraph{Baselines.}
We run EgoAllo~\cite{egoallo} and OmniEgoCap~\cite{omniegocap} with their released checkpoints and default settings, including their guidance optimization.
All methods receive the same camera trajectory, wrist observations, and floor height.

\paragraph{Metrics.}
Every metric is computed in the benchmark's world frame on its ground-truth skeleton.
MPJPE uses the 15 joints common to all skeletons: the pelvis, hips, knees, ankles, toes, shoulders, elbows, and wrists.
The body reprojection error is the 2D distance between the projected predicted and ground-truth joints, computed on the ground-truth joints that project inside the image, regardless of occlusion.
Wrist rotation and translation errors are measured on every frame, whether or not the wrist is in view.
Wrist jerk is the mean magnitude of the third temporal derivative of the predicted wrist positions.
It captures jitter, but overly smooth motion also scores low, so it should be read together with the wrist position error and compared with the ground truth.
The camera errors compare each method's predicted camera pose with the input trajectory.
EgoAllo predicts the body motion relative to the camera, so its camera error is zero by construction.
OmniEgoCap predicts global body motion with a learned alignment to the camera, so its camera error is nonzero.
Although Comet also predicts global motion, its root is imputed from the input camera trajectory at every denoising step, achieving a zero camera error.
For the predicted motion, a foot joint (ankle or toe) is in contact over an interval if its sole height is below 1\,cm, and foot skate is the mean horizontal speed of the foot joints over these intervals.
For self-penetration, the body is split into parts by dominant skinning weight, and a vertex penetrates if it lies inside a part that is not connected to its own part by a joint.
The overlap volume is half the sum of the area-weighted penetration depths, averaged over frames.

\paragraph{Additional metrics.}
\Cref{tab:supp_clean_full,tab:supp_real_full} report all metrics, of which the main paper shows a subset.
We additionally evaluate the feet (ankles and toes) on their own.
The angle errors of the body, wrists, and feet measure the angle at the camera center between the predicted and ground-truth joints.
They capture the same error as the reprojection error but do not depend on the image size or the focal length, so they are comparable across devices and benchmarks.
They are also unaffected by the inflation of the reprojection error near the image border, which is strong for the short focal lengths of egocentric cameras.

\paragraph{Wrist smoothness metrics.}
Besides the position jerk, we report the angular jerk of the wrists, the second temporal derivative of their angular velocity.
The jitter pass-through is the ratio of the jerk of the predicted wrists to that of the input wrists: it is 1 when a method copies the jitter of the input and 0 when it removes all of it.
These smoothness metrics are read differently on the two kinds of benchmarks.
On the mocap benchmarks, the input wrists are the ground truth, whose jerk comes from highly dynamic motion such as locomotion and is part of the valid motion.
A method should follow it, so values closer to the ground truth are better.
On the real-world benchmarks, the input wrists come from hand trackers, and their jerk is mostly detection noise that a method should suppress, so lower values are better.
On both kinds of benchmarks, a method can also lower its jerk with an overly smooth output that deviates from the input, so the jerk and pass-through should be read together with the accuracy metrics.

The wrist trajectories support this distinction.
\Cref{tab:supp_real_full} shows that the position pass-through of the ground truth against the detected wrists is only 0.32 on Ego-Exo4D and 0.21 on OmniEgoDB: the actual motion has about a third and a fifth of the jerk of the detections.
The frequency content of the wrist velocity agrees.
On the mocap benchmarks, less than 0.3\% of the variance of the ground-truth wrist velocity lies at frequencies above 8\,Hz, so the jerk of the ground truth reflects actual motion.
In contrast, 10\% (Ego-Exo4D) and 43\% (OmniEgoDB) of the variance of the detected wrist velocity lies above 8\,Hz, so most of the jerk of the detections is noise.
As noted above, the ground truth of the real-world benchmarks is itself noisy and inaccurate, so we show its jerk only as a reference (gray in \cref{tab:supp_real_full}).

\section{Additional Results}
\Cref{tab:supp_clean_full,tab:supp_real_full} extend the comparisons of Tabs.~1 and 2 of the main paper with all metrics.
\Cref{tab:supp_ablation_clean} extends Tab.~3 of the main paper with all metrics and three more variants that ablate the imputation and our egocentric motion representation.
The first variant passes the observations to the denoiser as a separate input, concatenated with the noisy motion and the mask, instead of imputing them as in Eq.~3 of the main paper.
Without imputation, the denoiser has to learn inpainting from data alone, which results in a higher MPJPE and more foot skate.
The second variant roots the skeleton at the pelvis: the motion is denoised in a pelvis-rooted representation, while the observations are provided as a separate input in our camera-rooted representation.
For the final IK optimization, the generated sample is re-rooted at the camera joint, which places the camera on the input trajectory.
Because of this mismatch between the representations, the denoiser has to learn the relation between the pelvis-rooted motion and the camera-rooted observations from data, and it follows the observations much less closely.
Although the IK optimization then enforces the observations, such a large correction further degrades the motion quality and increases foot skate.
The third variant does not impute the 2D keypoints but re-aims the joints to them: after each denoising step, every joint with an observed keypoint is rotated about the camera onto its keypoint ray, keeping its predicted distance to the camera.
The generated motion follows the keypoints less closely, with a higher MPJPE and much larger angle errors of the body and feet.
Likewise, \cref{tab:supp_ablation_noise} extends Tab.~4 of the main paper with all metrics and two more noise scales.
Overall, larger noise levels shift the motion toward the prior, which lowers foot skate and self-penetration but raises the angle errors of the body and feet.

\begin{figure*}[p]
\centering
\includegraphics[width=\textwidth]{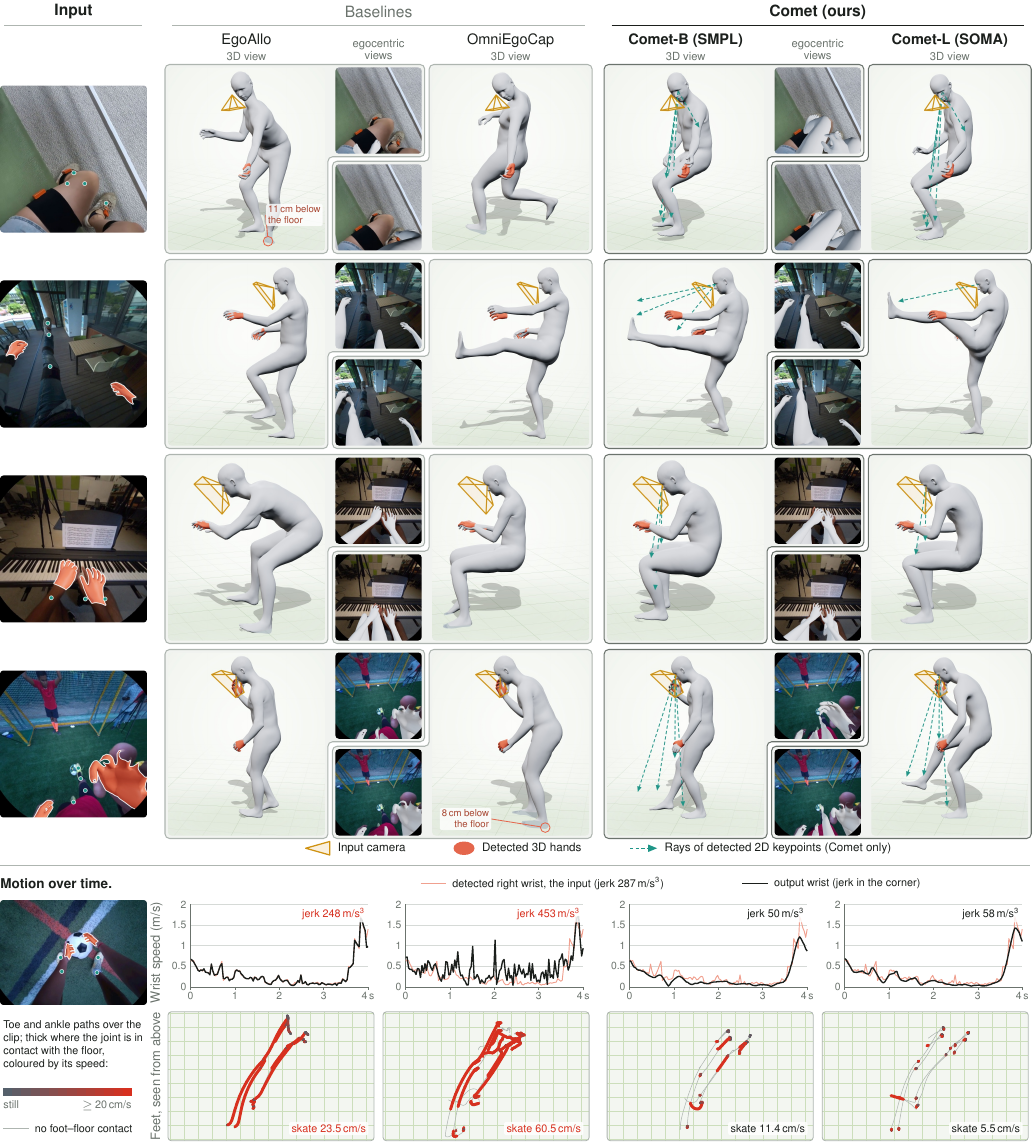}
\caption{\textbf{Qualitative comparison with the baselines on real-world video.}
All methods receive the same camera trajectory and detected wrists, and Comet also receives detected 2D body keypoints.
Top: from the noisy conditioning, the baselines generate unnatural poses that do not match the body parts visible in the input frames (see the overlays).
Comet reconstructs natural poses that agree with the visible body parts.
Bottom: the detected wrist trajectory is noisy, with frequent jerks, which EgoAllo closely reproduces and OmniEgoCap amplifies, and the motion of the baselines shows heavy foot sliding (red).
Comet suppresses the noise of the input wrists and reconstructs smooth motion, and its awareness of the observation noise keeps foot skate minimal.}
\label{fig:supp_baselines}
\end{figure*}

\Cref{fig:supp_baselines} compares Comet with the baselines qualitatively on real-world video.
All methods receive the same camera trajectory and detected wrists, and Comet also receives the detected 2D body keypoints.
When the wearer squats, stretches a leg, sits, or kicks a ball, the baselines often stand or keep both feet on the floor, and they sink into the floor, whereas the legs of Comet agree with the input frames where the legs are visible.
Over time, the baselines pass the jitter of the detected wrists on to the body or even amplify it, and their feet slide on the floor while in contact, whereas Comet produces smooth wrist motion and stable foot contacts.

\subsection{Humanoid Robot Motion}
Comet is not limited to human skeletons.
We train Comet-L (G1) on Rigplay~1~\cite{bonesrp01} retargeted to the Unitree G1 humanoid robot~\cite{g1}.
Since the G1 has no neck, we place its camera root at the robot's head, which is rigidly attached to its torso.

Applying this model to human egocentric video raises two challenges.
First, the G1 is much smaller than an adult and has a shorter arm reach, so a human camera trajectory and wrist poses are often out of the robot's reach.
We therefore map the observations into a robot-sized world.
Second, the camera orientation does not transfer to the robot's head.
A person looks around largely by moving the head on the neck, whereas the G1 can only reorient its head by bending or turning its whole torso, so following the camera orientation would make the robot bend over whenever the wearer looks down.
We therefore run Comet (SOMA) on the same human observations and transfer its chest orientation to the G1 head.
This retargeting of the egocentric trajectory can also be learned from paired human and robot motions.

\begin{figure*}[t]
\centering
\includegraphics[width=\textwidth]{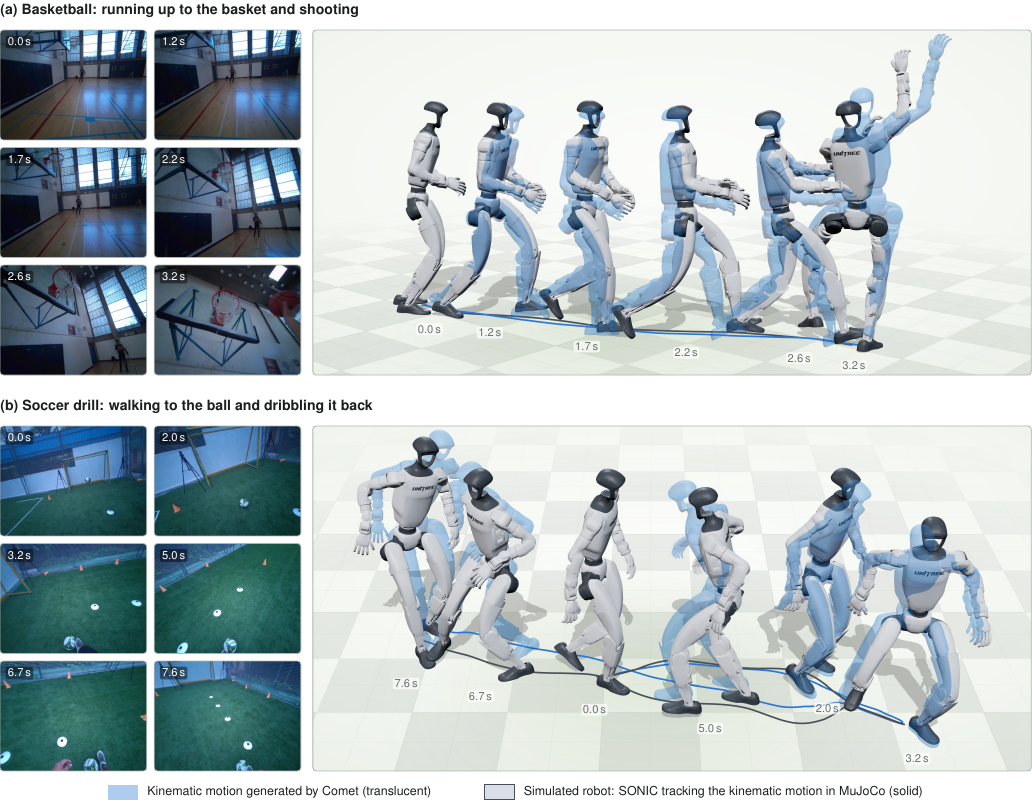}
\caption{\textbf{Humanoid robot motion from egocentric video.}
We generate kinematic G1 motion with Comet-L (G1) and track it with SONIC in MuJoCo.}
\label{fig:supp_g1}
\end{figure*}

We then track the kinematic motion generated by Comet-L (G1) in physics simulation with SONIC~\cite{sonic} in MuJoCo~\cite{mujoco}, as shown in \cref{fig:supp_g1}.
This shows that Comet offers a promising way to generate robot data directly from egocentric videos.

\clearpage
\begin{table*}[t]
\centering
\caption{Comparison on motion-capture benchmarks with clean observations, with all metrics. This table extends Tab.~1 of the main paper; the metrics are described in Sec.~4 of the main paper and in \cref{sec:supp_eval}. Since the input wrists are the ground truth, whose jerk is part of the valid motion, we compare the accuracy of the wrist motion rather than its smoothness.}
\vspace{-3mm}
\label{tab:supp_clean_full}
\scriptsize
\setlength{\tabcolsep}{3.0pt}
\ra{1.15}
\begin{tabular}{lccccccccc>{\color{gray}}c>{\color{gray}}c>{\color{gray}}c>{\color{gray}}cccccc}
\toprule
& \multicolumn{3}{c}{Body} & \multicolumn{2}{c}{Camera} & \multicolumn{8}{c}{Wrist} & \multicolumn{3}{c}{Feet} & & \\
\cmidrule(lr){2-4} \cmidrule(lr){5-6} \cmidrule(lr){7-14} \cmidrule(lr){15-17}
& MPJPE & angle & reproj. & pos. & rot. & pos. & rot. & angle & reproj. & jerk & ang. jerk & pass. & ang. pass. & pos. & angle & reproj. & & \\
Method & mm$\downarrow$ & deg$\downarrow$ & px$\downarrow$ & mm$\downarrow$ & deg$\downarrow$
  & mm$\downarrow$ & deg$\downarrow$ & deg$\downarrow$ & px$\downarrow$ & m/s$^3$$\rightarrow$ & rad/s$^3$$\rightarrow$ & $\rightarrow$ & $\rightarrow$
  & mm$\downarrow$ & deg$\downarrow$ & px$\downarrow$
  & \stackhead{Foot}{skate}{cm/s$\downarrow$} & \stackhead{Self-}{pene.}{cm$^3\downarrow$} \\
\midrule
\multicolumn{19}{l}{\textbf{Bones Seed~\cite{bonesseed}}} \\
Ground truth & -- & -- & -- & -- & -- & -- & -- & -- & -- & 99 & 1059 & 1.00 & 1.00 & -- & -- & -- & 2.71 & 14.2 \\
\multicolumn{19}{l}{\textit{Camera + wrists}} \\
EgoAllo~\cite{egoallo}         & 109.2 & 10.48 & 82.2 & \textbf{0.0} & \textbf{0.0} & 0.8 & 0.4 & 0.12 & 0.6 & 111 & 1157 & 1.14 & 0.99 & 166.6 & 10.91 & 95.9 & 18.41 & 154.6 \\
OmniEgoCap~\cite{omniegocap}   & 100.1 & 10.41 & 80.3 & 8.5 & 4.7 & 30.3 & 5.7 & 3.61 & 19.4 & 134 & 679 & 1.82 & 0.69 & 153.8 & 10.79 & 100.2 & 22.12 & 68.1 \\
Comet-B (SMPL)                 & 81.8 & 9.15 & 68.9 & \textbf{0.0} & \textbf{0.0} & 0.6 & \textbf{0.0} & 0.03 & 0.1 & 100 & 1059 & 1.02 & 1.00 & 126.1 & 8.45 & 73.9 & 9.37 & 65.8 \\
Comet-B (SOMA)                 & 46.4 & 5.77 & 43.7 & \textbf{0.0} & \textbf{0.0} & \textbf{0.1} & \textbf{0.0} & 0.01 & \textbf{0.0} & 98 & 1059 & 0.99 & 1.00 & 83.2 & 7.11 & 66.1 & 5.91 & 16.3 \\
Comet-L (SOMA)                 & \textbf{27.8} & \textbf{3.83} & \textbf{29.5} & \textbf{0.0} & \textbf{0.0} & \textbf{0.1} & \textbf{0.0} & \textbf{0.00} & \textbf{0.0} & 98 & 1059 & 0.99 & 1.00 & \textbf{50.3} & \textbf{4.63} & \textbf{49.9} & \textbf{5.04} & \textbf{15.5} \\
\multicolumn{19}{l}{\textit{Camera + wrists + 2D body keypoints}} \\
Comet-B (SMPL)                 & 77.6 & 5.11 & 35.3 & 0.0 & 0.0 & 0.6 & 0.0 & 0.03 & 0.1 & 100 & 1059 & 1.04 & 1.00 & 116.9 & 3.88 & 34.9 & 8.32 & 62.4 \\
Comet-B (SOMA)                 & 41.5 & 2.04 & 13.7 & 0.0 & 0.0 & 0.1 & 0.0 & 0.01 & 0.0 & 98 & 1059 & 0.99 & 1.00 & 72.4 & 0.97 & 6.5 & 5.64 & 17.6 \\
Comet-L (SOMA)                 & 24.9 & 1.61 & 11.4 & 0.0 & 0.0 & 0.1 & 0.0 & 0.00 & 0.0 & 98 & 1059 & 0.99 & 1.00 & 43.5 & 0.75 & 4.6 & 5.06 & 15.1 \\
\midrule
\multicolumn{19}{l}{\textbf{AMASS~\cite{amass}}} \\
Ground truth & -- & -- & -- & -- & -- & -- & -- & -- & -- & 117 & 1249 & 1.00 & 1.00 & -- & -- & -- & 6.91 & 6.9 \\
\multicolumn{19}{l}{\textit{Camera + wrists}} \\
EgoAllo~\cite{egoallo}         & 72.7 & 7.45 & 61.3 & \textbf{0.0} & \textbf{0.0} & 0.6 & 0.3 & 0.09 & 0.5 & 116 & 862 & 1.00 & 0.75 & 119.8 & 8.12 & 65.8 & 19.71 & 43.2 \\
OmniEgoCap~\cite{omniegocap}   & 69.5 & 6.93 & 63.1 & 6.1 & 3.4 & 30.9 & 4.7 & 3.10 & 17.6 & 151 & 728 & 1.42 & 0.63 & 112.0 & 7.13 & 63.3 & 25.33 & 12.2 \\
Comet-B (SMPL)                 & \textbf{38.1} & \textbf{4.54} & \textbf{37.9} & \textbf{0.0} & \textbf{0.0} & 0.5 & \textbf{0.0} & 0.01 & 0.1 & 117 & 1249 & 1.00 & 1.00 & \textbf{66.7} & \textbf{4.73} & \textbf{39.0} & 10.66 & 15.3 \\
Comet-B (SOMA)                 & 82.6 & 7.92 & 66.8 & \textbf{0.0} & \textbf{0.0} & 0.2 & \textbf{0.0} & \textbf{0.00} & \textbf{0.0} & 116 & 1249 & 0.99 & 1.00 & 126.2 & 7.96 & 68.4 & \textbf{6.94} & 6.6 \\
Comet-L (SOMA)                 & 73.9 & 6.70 & 56.8 & \textbf{0.0} & \textbf{0.0} & \textbf{0.1} & \textbf{0.0} & \textbf{0.00} & \textbf{0.0} & 117 & 1249 & 1.00 & 1.00 & 105.7 & 6.41 & 56.4 & 7.47 & \textbf{2.9} \\
\multicolumn{19}{l}{\textit{Camera + wrists + 2D body keypoints}} \\
Comet-B (SMPL)                 & 35.5 & 2.33 & 17.9 & 0.0 & 0.0 & 0.5 & 0.0 & 0.01 & 0.1 & 117 & 1249 & 1.00 & 1.00 & 60.3 & 2.07 & 15.9 & 10.08 & 12.6 \\
Comet-B (SOMA)                 & 72.6 & 1.85 & 12.5 & 0.0 & 0.0 & 0.2 & 0.0 & 0.01 & 0.0 & 116 & 1249 & 0.99 & 1.00 & 100.6 & 1.09 & 6.2 & 7.82 & 6.2 \\
Comet-L (SOMA)                 & 66.4 & 1.74 & 12.5 & 0.0 & 0.0 & 0.1 & 0.0 & 0.00 & 0.0 & 117 & 1249 & 1.00 & 1.00 & 86.0 & 0.87 & 5.1 & 8.09 & 3.0 \\
\bottomrule
\end{tabular}
\end{table*}

\begin{table*}[t]
\centering
\caption{Comparison on real-world benchmarks with detected observations, with all metrics. This table extends Tab.~2 of the main paper; the metrics are described in Sec.~4 of the main paper and in \cref{sec:supp_eval}. The pseudo ground truth is itself inaccurate, as its foot skate shows, so its wrist smoothness metrics (gray) serve only as a reference. The input detected wrists are noisy: the ground truth has a pass-through of only 0.21--0.32 against them. The large wrist errors of all methods stem from these detections, so we gray out the wrist accuracy metrics and instead compare the quality of the wrist motion with the jerk and pass-through. See \emph{Wrist smoothness metrics} in \cref{sec:supp_eval}.}
\vspace{-3mm}
\label{tab:supp_real_full}
\scriptsize
\setlength{\tabcolsep}{3.0pt}
\ra{1.15}
\begin{tabular}{lccccc>{\color{gray}}c>{\color{gray}}c>{\color{gray}}c>{\color{gray}}cccccccccc}
\toprule
& \multicolumn{3}{c}{Body} & \multicolumn{2}{c}{Camera} & \multicolumn{8}{c}{Wrist} & \multicolumn{3}{c}{Feet} & & \\
\cmidrule(lr){2-4} \cmidrule(lr){5-6} \cmidrule(lr){7-14} \cmidrule(lr){15-17}
& MPJPE & angle & reproj. & pos. & rot. & pos. & rot. & angle & reproj. & jerk & ang. jerk & pass. & ang. pass. & pos. & angle & reproj. & & \\
Method & mm$\downarrow$ & deg$\downarrow$ & px$\downarrow$ & mm$\downarrow$ & deg$\downarrow$
  & mm$\downarrow$ & deg$\downarrow$ & deg$\downarrow$ & px$\downarrow$ & m/s$^3$$\downarrow$ & rad/s$^3$$\downarrow$ & $\downarrow$ & $\downarrow$
  & mm$\downarrow$ & deg$\downarrow$ & px$\downarrow$
  & \stackhead{Foot}{skate}{cm/s$\downarrow$} & \stackhead{Self-}{pene.}{cm$^3\downarrow$} \\
\midrule
\multicolumn{19}{l}{\textbf{Ego-Exo4D~\cite{egoexo4d}}} \\
Ground truth & -- & -- & -- & -- & -- & \textcolor{gray}{--} & \textcolor{gray}{--} & \textcolor{gray}{--} & \textcolor{gray}{--} & \textcolor{gray}{134} & \textcolor{gray}{603} & \textcolor{gray}{0.32} & \textcolor{gray}{0.54} & -- & -- & -- & 20.60 & 88.4 \\
Detected wrists & -- & -- & -- & -- & -- & -- & -- & -- & -- & 400 & 1142 & 1.00 & 1.00 & -- & -- & -- & -- & -- \\
\multicolumn{19}{l}{\textit{Camera + detected wrists}} \\
EgoAllo~\cite{egoallo}         & 164.7 & 10.75 & 84.5 & \textbf{0.0} & \textbf{0.0} & 156.8 & 38.7 & 6.84 & 44.6 & 231 & 709 & 0.77 & 0.83 & 215.3 & 8.87 & 65.0 & 20.21 & 169.3 \\
OmniEgoCap~\cite{omniegocap}   & 156.8 & 11.44 & 85.0 & 13.1 & 7.1 & 146.8 & 37.0 & 7.18 & 44.6 & 196 & 729 & 0.52 & 0.66 & 217.6 & 9.39 & 63.0 & 31.42 & 68.1 \\
Comet-B (SMPL)                 & \textbf{132.9} & \textbf{9.31} & 84.8 & \textbf{0.0} & \textbf{0.0} & 141.1 & 39.6 & 6.20 & 40.1 & \textbf{50} & \textbf{295} & \textbf{0.12} & \textbf{0.25} & \textbf{178.0} & \textbf{7.51} & \textbf{52.4} & 8.64 & 43.3 \\
Comet-B (SOMA)                 & 145.9 & 10.35 & 89.5 & \textbf{0.0} & \textbf{0.0} & 147.6 & 38.8 & 6.39 & 40.3 & 53 & 298 & 0.13 & 0.26 & 204.9 & 8.28 & 59.6 & \textbf{5.67} & \textbf{20.0} \\
Comet-L (SOMA)                 & 138.5 & 9.66 & \textbf{78.5} & \textbf{0.0} & \textbf{0.0} & 146.6 & 37.7 & 6.40 & 40.9 & 63 & 412 & 0.16 & 0.34 & 184.9 & 7.92 & 60.2 & 5.73 & 22.5 \\
\multicolumn{19}{l}{\textit{Camera + detected wrists + detected 2D body keypoints}} \\
Comet-B (SMPL)                 & 122.9 & 7.37 & 63.8 & 0.0 & 0.0 & 141.5 & 39.5 & 6.13 & 39.4 & 50 & 300 & 0.12 & 0.26 & 154.0 & 5.83 & 39.4 & 9.38 & 45.6 \\
Comet-B (SOMA)                 & 125.1 & 6.57 & 51.9 & 0.0 & 0.0 & 148.4 & 38.8 & 6.36 & 39.8 & 54 & 303 & 0.13 & 0.26 & 153.5 & 5.09 & 34.0 & 6.18 & 30.0 \\
Comet-L (SOMA)                 & 122.3 & 6.93 & 52.6 & 0.0 & 0.0 & 147.2 & 37.9 & 6.29 & 39.7 & 64 & 416 & 0.16 & 0.35 & 147.8 & 5.19 & 35.8 & 6.16 & 23.7 \\
\midrule
\multicolumn{19}{l}{\textbf{OmniEgoDB~\cite{omniegocap}}} \\
Ground truth & -- & -- & -- & -- & -- & \textcolor{gray}{--} & \textcolor{gray}{--} & \textcolor{gray}{--} & \textcolor{gray}{--} & \textcolor{gray}{84} & \textcolor{gray}{603} & \textcolor{gray}{0.21} & \textcolor{gray}{0.26} & -- & -- & -- & 22.39 & -- \\
Detected wrists & -- & -- & -- & -- & -- & -- & -- & -- & -- & 852 & 2384 & 1.00 & 1.00 & -- & -- & -- & -- & -- \\
\multicolumn{19}{l}{\textit{Camera + detected wrists}} \\
EgoAllo~\cite{egoallo}         & 135.7 & 9.41 & 118.5 & \textbf{0.0} & \textbf{0.0} & 155.1 & 48.7 & 12.25 & 155.9 & 295 & 1208 & 0.64 & 0.78 & 162.8 & 8.43 & 103.1 & 18.86 & 147.8 \\
OmniEgoCap~\cite{omniegocap}   & 124.6 & 9.95 & 125.4 & 7.5 & 4.2 & 144.4 & 45.5 & 12.91 & 155.8 & 271 & 1147 & 0.52 & 0.55 & 160.1 & 8.87 & 108.8 & 25.37 & 35.9 \\
Comet-B (SMPL)                 & \textbf{106.0} & 8.40 & 106.8 & \textbf{0.0} & \textbf{0.0} & 131.1 & 49.8 & 10.57 & 129.2 & \textbf{41} & \textbf{267} & \textbf{0.10} & \textbf{0.11} & \textbf{133.4} & 7.65 & 94.5 & 6.95 & 37.1 \\
Comet-B (SOMA)                 & 119.5 & 8.31 & 103.0 & \textbf{0.0} & \textbf{0.0} & 149.2 & 48.7 & 10.86 & 131.2 & 43 & 294 & 0.11 & 0.13 & 143.9 & 7.17 & 86.0 & \textbf{5.57} & 23.0 \\
Comet-L (SOMA)                 & 116.6 & \textbf{8.21} & \textbf{99.7} & \textbf{0.0} & \textbf{0.0} & 141.4 & 47.0 & 10.68 & 126.8 & 47 & 391 & 0.12 & 0.17 & 140.9 & \textbf{7.12} & \textbf{84.7} & 7.78 & \textbf{14.8} \\
\multicolumn{19}{l}{\textit{Camera + detected wrists + detected 2D body keypoints}} \\
Comet-B (SMPL)                 & 103.4 & 6.47 & 78.3 & 0.0 & 0.0 & 130.7 & 50.0 & 10.18 & 123.7 & 41 & 270 & 0.10 & 0.11 & 127.4 & 5.86 & 68.5 & 6.98 & 35.9 \\
Comet-B (SOMA)                 & 114.5 & 5.85 & 69.2 & 0.0 & 0.0 & 149.2 & 48.8 & 10.78 & 130.5 & 43 & 300 & 0.11 & 0.13 & 132.6 & 5.07 & 57.5 & 6.01 & 24.8 \\
Comet-L (SOMA)                 & 112.9 & 6.00 & 69.6 & 0.0 & 0.0 & 142.0 & 47.2 & 10.51 & 124.7 & 48 & 396 & 0.12 & 0.17 & 131.6 & 4.98 & 55.1 & 8.17 & 16.3 \\
\bottomrule
\end{tabular}
\end{table*}

\begin{table*}[t]
\centering
\caption{Ablation of Comet-B (SOMA) on motion-capture benchmarks with clean camera, wrist, and 2D body keypoint observations. This table extends Tab.~3 of the main paper (top) with three variants (bottom): with the observations given to the denoiser as a separate input instead of imputed, with a pelvis-rooted instead of a camera-rooted skeleton, and with the 2D keypoints applied by re-aiming the joints to them instead of imputed. We omit the camera errors, which are zero for all variants except the pelvis-rooted skeleton without IK optimization (32.6 / 39.7\,mm and 0.94 / 0.94$^\circ$ on Bones Seed / AMASS). The metrics are described in Sec.~4 of the main paper and in \cref{sec:supp_eval}.}
\vspace{-3mm}
\label{tab:supp_ablation_clean}
\scriptsize
\setlength{\tabcolsep}{3.0pt}
\ra{1.2}
\begin{tabular}{l*{8}{c}c*{8}{c}}
\toprule
& \multicolumn{8}{c}{Bones Seed~\cite{bonesseed}} & & \multicolumn{8}{c}{AMASS~\cite{amass}} \\
\cmidrule(lr){2-9} \cmidrule(lr){11-18}
& \multicolumn{3}{c}{Body} & \multicolumn{2}{c}{Wrist} & Feet & &
& & \multicolumn{3}{c}{Body} & \multicolumn{2}{c}{Wrist} & Feet & & \\
\cmidrule(lr){2-4} \cmidrule(lr){5-6} \cmidrule(lr){7-7} \cmidrule(lr){11-13} \cmidrule(lr){14-15} \cmidrule(lr){16-16}
\multirow{2}{*}{Method}
& MPJPE & angle & reproj. & pos. & rot. & angle & &
& & MPJPE & angle & reproj. & pos. & rot. & angle & &
 \\
& mm$\downarrow$ & deg$\downarrow$ & px$\downarrow$ & mm$\downarrow$ & deg$\downarrow$ & deg$\downarrow$
  & \stackhead{Foot}{skate}{cm/s$\downarrow$} & \stackhead{Self-}{pene.}{cm$^3\downarrow$}
& & mm$\downarrow$ & deg$\downarrow$ & px$\downarrow$ & mm$\downarrow$ & deg$\downarrow$ & deg$\downarrow$
  & \stackhead{Foot}{skate}{cm/s$\downarrow$} & \stackhead{Self-}{pene.}{cm$^3\downarrow$}
 \\
\midrule
Comet-B (SOMA)                             & \textbf{41.5} & \textbf{2.04} & \textbf{13.7} & \textbf{0.1} & \textbf{0.0} & 0.97 & \textbf{5.64} & 17.6
                                           & & \textbf{72.6} & 1.85 & 12.5 & 0.2 & \textbf{0.0} & 1.09 & \textbf{7.82} & 6.2 \\
\quad w/o text-to-motion pretraining       & 47.8 & 2.11 & 14.9 & \textbf{0.1} & \textbf{0.0} & \textbf{0.91} & 6.19 & 17.6
                                           & & 75.6 & \textbf{1.74} & 12.3 & \textbf{0.1} & \textbf{0.0} & \textbf{1.02} & 9.89 & 7.3 \\
\quad w/o separate clean/noisy masks       & 48.1 & 2.28 & 16.3 & 0.2 & \textbf{0.0} & 1.10 & 6.02 & 18.9
                                           & & 75.7 & 1.93 & 13.3 & 0.2 & \textbf{0.0} & 1.31 & 9.23 & \textbf{4.9} \\
\quad w/o IK optimization                  & 42.1 & 2.05 & \textbf{13.7} & 4.7 & \textbf{0.0} & 0.97 & 5.65 & 17.1
                                           & & 73.0 & 1.83 & \textbf{12.2} & 5.3 & \textbf{0.0} & 1.09 & 7.83 & 6.1 \\
\midrule
\quad w/ observations as separate input    & 47.7 & 2.41 & 16.2 & \textbf{0.1} & \textbf{0.0} & 1.31 & 7.04 & 19.0
                                           & & 76.0 & 2.00 & 13.8 & 0.2 & \textbf{0.0} & 1.27 & 10.46 & 8.4 \\
\qquad w/o IK optimization                 & 48.4 & 2.41 & 16.3 & 4.6 & \textbf{0.0} & 1.31 & 7.04 & 19.4
                                           & & 76.5 & 1.99 & 13.6 & 5.3 & \textbf{0.0} & 1.27 & 10.46 & 8.3 \\
\quad w/ pelvis-rooted skeleton            & 50.5 & 3.06 & 20.9 & \textbf{0.1} & \textbf{0.0} & 1.48 & 8.10 & 16.5
                                           & & 82.1 & 2.70 & 18.4 & 0.2 & \textbf{0.0} & 1.18 & 11.33 & 6.7 \\
\qquad w/o IK optimization                 & 65.7 & 4.50 & 36.0 & 33.1 & 2.5 & 2.72 & 7.46 & \textbf{15.0}
                                           & & 96.5 & 3.98 & 28.0 & 40.2 & 2.6 & 2.35 & 10.32 & 6.7 \\
\quad w/ re-aiming joints to keypoints     & 44.0 & 3.26 & 23.0 & \textbf{0.1} & \textbf{0.0} & 3.11 & 6.14 & 15.3
                                           & & 77.0 & 3.58 & 27.5 & 0.2 & \textbf{0.0} & 2.85 & 8.82 & 5.5 \\
\bottomrule
\end{tabular}
\end{table*}

\begin{table*}[t]
\centering
\caption{Ablation of the noise-aware design of Comet-B (SOMA) on real-world benchmarks with detected wrists and 2D body keypoints. This table extends Tab.~4 of the main paper with all metrics and two more noise scales. (bottom) Scaling the test-time noise levels. As in \cref{tab:supp_real_full}, the wrist position errors (gray) mainly reflect the detections. We omit the camera errors, which are zero for all variants. The metrics are described in Sec.~4 of the main paper and in \cref{sec:supp_eval}.}
\vspace{-3mm}
\label{tab:supp_ablation_noise}
\scriptsize
\setlength{\tabcolsep}{2.6pt}
\ra{1.2}
\begin{tabular}{lccc>{\color{gray}}cccccccccc>{\color{gray}}cccccc}
\toprule
& \multicolumn{9}{c}{Ego-Exo4D~\cite{egoexo4d}} & & \multicolumn{9}{c}{OmniEgoDB~\cite{omniegocap}} \\
\cmidrule(lr){2-10} \cmidrule(lr){12-20}
& \multicolumn{3}{c}{Body} & \multicolumn{3}{c}{Wrist} & Feet & &
& & \multicolumn{3}{c}{Body} & \multicolumn{3}{c}{Wrist} & Feet & & \\
\cmidrule(lr){2-4} \cmidrule(lr){5-7} \cmidrule(lr){8-8} \cmidrule(lr){12-14} \cmidrule(lr){15-17} \cmidrule(lr){18-18}
\multirow{2}{*}{Method}
& MPJPE & angle & reproj. & pos. & jerk & pass. & angle & &
& & MPJPE & angle & reproj. & pos. & jerk & pass. & angle & &
 \\
& mm$\downarrow$ & deg$\downarrow$ & px$\downarrow$ & mm$\downarrow$ & m/s$^3\downarrow$ & $\downarrow$ & deg$\downarrow$
  & \stackhead{Foot}{skate}{cm/s$\downarrow$} & \stackhead{Self-}{pene.}{cm$^3\downarrow$}
& & mm$\downarrow$ & deg$\downarrow$ & px$\downarrow$ & mm$\downarrow$ & m/s$^3\downarrow$ & $\downarrow$ & deg$\downarrow$
  & \stackhead{Foot}{skate}{cm/s$\downarrow$} & \stackhead{Self-}{pene.}{cm$^3\downarrow$}
 \\
\midrule
Comet-B (SOMA)                     & \textbf{125.1} & 6.57 & 51.9 & 148.4 & \textbf{54} & \textbf{0.13} & \textbf{5.09} & \textbf{6.18} & \textbf{30.0}
                                   & & \textbf{114.5} & 5.85 & 69.2 & 149.2 & \textbf{43} & \textbf{0.11} & 5.07 & \textbf{6.01} & \textbf{24.8} \\
\quad w/o noise-aware training     & 128.8 & \textbf{6.55} & \textbf{51.7} & 151.2 & 132 & 0.44 & 5.28 & 8.29 & 30.4
                                   & & 117.5 & \textbf{5.80} & \textbf{68.9} & 146.9 & 307 & 0.57 & \textbf{4.94} & 8.32 & 38.6 \\
\midrule
\multicolumn{20}{l}{\textit{Scaled test-time noise levels}} \\
$\times 0.25$                      & 127.4 & 5.88 & 42.5 & 149.0 & 55 & 0.13 & 4.47 & 7.67 & 59.4
                                   & & 120.2 & 5.65 & 66.9 & 146.8 & 50 & 0.13 & 4.82 & 6.60 & 33.3 \\
$\times 0.5$                       & 122.7 & 5.79 & 42.1 & 149.1 & 54 & 0.13 & 4.34 & 7.12 & 44.0
                                   & & 117.1 & 5.59 & 66.1 & 147.3 & 46 & 0.12 & 4.76 & 6.32 & 29.1 \\
$\times 0.75$                      & 121.7 & 5.84 & 43.2 & 148.7 & 54 & 0.13 & 4.50 & 6.58 & 36.2
                                   & & 115.4 & 5.65 & 66.9 & 148.3 & 44 & 0.11 & 4.86 & 6.15 & 26.9 \\
$\times 1$ (ours)                  & 125.1 & 6.57 & 51.9 & 148.4 & 54 & 0.13 & 5.09 & 6.18 & 30.0
                                   & & 114.5 & 5.85 & 69.2 & 149.2 & 43 & 0.11 & 5.07 & 6.01 & 24.8 \\
$\times 1.5$                       & 141.3 & 9.52 & 81.6 & 148.0 & 53 & 0.13 & 7.49 & 5.72 & 18.6
                                   & & 115.3 & 6.80 & 83.8 & 150.8 & 41 & 0.10 & 5.88 & 5.83 & 21.3 \\
$\times 2$                         & 146.2 & 10.33 & 89.4 & 148.0 & 53 & 0.13 & 8.32 & 5.67 & 20.2
                                   & & 117.9 & 7.92 & 98.8 & 152.4 & 40 & 0.10 & 7.05 & 5.72 & 21.1 \\
$\times 4$                         & 145.9 & 10.35 & 89.5 & 147.6 & 53 & 0.13 & 8.28 & 5.67 & 20.0
                                   & & 118.5 & 8.14 & 102.1 & 153.9 & 39 & 0.10 & 7.08 & 5.72 & 19.1 \\
\bottomrule
\end{tabular}
\end{table*}

\clearpage

{
    \small
    \bibliographystyle{ieeenat_fullname}
    \bibliography{main}
}

\end{document}